\documentclass[10pt]{article}

\usepackage[paperwidth=155mm,paperheight=235mm,textwidth=122mm,hmarginratio=1:1,
            top=22mm,headheight=12pt,headsep=5.5mm,textheight=196mm,footskip=8mm]{geometry}

\usepackage[T1]{fontenc}
\usepackage{mathptmx}
\usepackage[scaled=0.92]{helvet}
\usepackage{microtype}

\usepackage{amsmath,amssymb,amsthm,mathtools,bm}
\usepackage{graphicx}
\usepackage{booktabs,array}
\usepackage{float}
\usepackage{enumitem}
\usepackage{xcolor}
\usepackage{marvosym}
\usepackage{tikz}
\usetikzlibrary{arrows.meta,positioning,fit,backgrounds,calc,decorations.pathreplacing}
\definecolor{cblue}{RGB}{40,70,200}
\definecolor{cgreen}{RGB}{0,120,60}
\definecolor{cred}{RGB}{200,30,30}
\definecolor{cgrey}{RGB}{120,120,120}
\newcommand{\Fl}[3]{1/(1+exp(-((#1)-(#2))/(#3)))}

\usepackage[natbibapa]{apacite}
\def\refdoi#1{\url{#1}}
\AtBeginDocument{\urlstyle{same}}
\AtBeginDocument{}

\definecolor{linkblue}{RGB}{0,82,155}
\usepackage[colorlinks=true,linkcolor=linkblue,citecolor=linkblue,urlcolor=linkblue]{hyperref}
\usepackage[capitalise,noabbrev]{cleveref}

\usepackage{titlesec}
\titleformat{\section}{\sffamily\bfseries\fontsize{11}{13}\selectfont}{\thesection}{0.5em}{}
\titleformat{\subsection}{\sffamily\bfseries\fontsize{10}{12}\selectfont}{\thesubsection}{0.5em}{}
\titleformat{\subsubsection}{\sffamily\fontsize{10}{12}\selectfont}{\thesubsubsection}{0.5em}{}
\titleformat{\paragraph}[runin]{\normalfont\bfseries}{}{0pt}{}
\titlespacing*{\section}{0pt}{16pt plus 3pt minus 2pt}{8pt}
\titlespacing*{\subsection}{0pt}{12pt plus 2pt minus 2pt}{6pt}
\titlespacing*{\subsubsection}{0pt}{10pt plus 2pt minus 2pt}{5pt}
\titlespacing*{\paragraph}{0pt}{6pt plus 2pt}{0.5em}

\usepackage{caption}
\usepackage{lastpage}
\usepackage{fancyhdr}
\fancypagestyle{firstpage}{\fancyhf{}}

\setlist{itemsep=2pt,topsep=4pt}
\theoremstyle{plain}
\newtheorem{theorem}{Theorem}

\newtheorem{lemma}[theorem]{Lemma}
\newtheorem{corollary}[theorem]{Corollary}
\newtheorem{conjecture}[theorem]{Conjecture}
\theoremstyle{definition}
\newtheorem{definition}{Definition}

\theoremstyle{remark}
\newtheorem{remark}{Remark}
\crefname{assumption}{Assumption}{Assumptions}
\crefname{conjecture}{Conjecture}{Conjectures}

\newcommand{\Smask}{\mathcal{S}}
\newcommand{\cA}{\mathcal{A}}
\newcommand{\cD}{\mathcal{D}}
\newcommand{\cG}{\mathcal{H}}
\newcommand{\cP}{\mathcal{P}}
\newcommand{\E}{\mathbb{E}}
\newcommand{\Prob}{\mathbb{P}}
\newcommand{\R}{\mathbb{R}}
\newcommand{\one}{\mathbf{1}}
\newcommand{\down}{{\downarrow}}

\newcommand{\tauhat}{\widehat{\tau}}
\newcommand{\Fbar}{\overline{F}}
\newcommand{\TV}{\mathrm{TV}}
\DeclareMathOperator*{\argmin}{arg\,min}

\begin{document}
\thispagestyle{firstpage}

\begin{flushleft}
{\sffamily\bfseries\fontsize{15}{18}\selectfont Conformal Prediction with Nested Modality Masks\par}
\vspace{12pt}
{\sffamily\bfseries\fontsize{10}{12}\selectfont Alireza Moayedikia\textsuperscript{1}\par}
\end{flushleft}
\vspace{14pt}

\noindent{\sffamily\bfseries\fontsize{11}{13}\selectfont Abstract}\par\vspace{3pt}
\noindent Multimodal classifiers with incomplete inputs need prediction sets that are valid conditionally on which modalities are present. Mondrian calibration by modality-presence mask provides this but splits the calibration data across exponentially many masks, leaving rare masks with unstable or trivial thresholds. We study calibration that pools scores across masks ordered by inclusion of their observed modalities. If removing modalities never lowers the conformity-score quantile at the target level, a condition we call quantile dominance, then calibrating a mask on scores pooled from masks with fewer modalities is training-conditionally valid for every mask simultaneously with no assumption on the missingness mechanism; when the condition fails, the coverage loss is bounded by a one-sided discrepancy between the relevant quantiles. A data-driven pooling set, chosen without sample splitting, satisfies an oracle inequality and is never worse than mask-wise calibration. A minimax lower bound shows that per-mask sharpness over the dominance class is still governed by the calibration points carrying the exact mask, so dominance makes validity cheap while sharpness is attainable only adaptively. In synthetic experiments the bounds held in every setting, and under label-dependent missingness that preserves dominance, methods that re-mask calibration points under-covered while nested pooling remained valid. On three multimodal benchmarks with an evidential score, the condition held on two datasets once the score included a vacuity term; with this score, nested pooling kept per-mask coverage valid across calibration samples on all three datasets, unlike every method with an averaged or group-level guarantee, at the cost of larger prediction sets.

\vspace{8pt}

\begingroup
\renewcommand{\thefootnote}{}
\setlength{\footnotesep}{8pt}
\footnotetext{\hspace{-1.8em}\raisebox{-0.5pt}{\Letter}\enspace Alireza Moayedikia\\ \hspace*{1.2em}\href{mailto:amoayedikia@swin.edu.au}{amoayedikia@swin.edu.au}}
\footnotetext{\hspace{-1.8em}\textsuperscript{1}\enspace Department of Business Technology and Entrepreneurship, Swinburne University of Technology, Hawthorn, VIC 3122, Australia}
\endgroup

\clearpage

\section{Introduction}
\label{sec:intro}

When some input streams of a multimodal classifier are unavailable at test time, the accuracy of a trained model can drop sharply \citep[Section~3 and Table~1]{ma2022multimodal}, and its score distribution changes with the set of modalities present. A single calibration threshold then mixes regimes and can miscover particular modality configurations: under a pooled threshold whose score distribution is continuous, the over-coverage of some groups is exactly offset by the under-coverage of others in a sum weighted by the group probabilities, with a distortion governed by the spread of the group quantiles \citep[Theorems~1--2]{gao2026burden}. Mondrian conformal prediction \citep{vovk2005algorithmic,vovk2012conditional} resolves this by calibrating separately within each modality-presence mask, and has been used for multimodal classification \citep{moayedikia2026conformal} and regression \citep[Proposition~2]{azizi2026conformal} with missing modalities. Conformal calibration has also been applied to retrieval with incomplete multimodal queries \citep{li2024any2any}. As the number of modalities grows, however, the calibration set is split into exponentially many groups, one for each non-empty mask, and the per-group sample size controls both the variability of the realised coverage and the width of the resulting sets \citep[Section~1]{ding2023class}.

Several lines of work address calibration with many groups. Clustered conformal prediction pools classes with similar score distributions and loses at most the within-cluster Kolmogorov--Smirnov distance in class-conditional coverage \citep[Proposition~3]{ding2023class}. Conditional-calibration methods obtain coverage over finite families of overlapping groups \citep[Corollary~1]{gibbs2025conformal}, with training-conditional error bounds that grow with the square root of the number of groups and inversely with the probability of each group \citep[Corollary~3.3]{bairaktari2025kandinsky}, building on group-conditional quantile regression \citep[Theorem~3.1]{jung2023batch}; for groups that partition the input space, quantile regression on the calibration sample attains a one-sided bound of this form with explicit constants \citep[Corollary~2.2]{duchi2025few}. These bounds match the minimax lower bound for binary witness classes of finite VC dimension \citep[Theorem~1]{areces2024two}. For missing covariates, mask-conditional validity can be obtained by augmenting calibration points with additional missingness under missing-completely-at-random (MCAR) assumptions and a stochastic-domination condition on conditional quantiles \citep[Theorem~5.3]{zaffran2023conformal}, and approximate mask-conditional coverage for all masks has been obtained through tree-embedding quantile regression with an estimation error of the order of the inverse fourth root of the calibration size at a fixed regularisation level, together with a regularisation bias and a representation error \citep[Theorem~3.7]{fan2026beyond}, which gives the inverse eighth root once the regularisation is tuned \citep[Appendix~D.1]{fan2026beyond}. Without restrictions on the distribution, mask-conditional validity forces uninformative sets for masks that are rare relative to the sample size \citep[Theorem~2.3]{zaffran2024predictive}. Under any missingness mechanism, exact mask-conditional validity is available when the likelihood ratio between artificially masked and genuinely incomplete data is known \citep[Theorems~1--2]{fan2026mask}, and nonexchangeable conformal prediction \citep[Theorem~2]{barber2023conformal} attains it up to a total-variation term \citep[Theorem~2]{kong2025fair}. Borrowing strength across groups has also been studied for hierarchically structured data \citep[Theorem~4]{dunn2023distribution}, including prediction for groups with few observations \citep[Theorem~2.1]{mallick2026generalized}.

None of these results exploits the order structure of the modality masks. Masks are partially ordered by inclusion, with one mask nested in another when it observes a subset of its modalities, and it is natural to expect that a classifier is less certain when it sees fewer modalities. This paper turns that expectation into a calibration principle and characterises what it can and cannot deliver.

\paragraph{Contributions.}
\begin{enumerate}[label=(\roman*)]
\item We define dominance classes of score distributions ordered by mask inclusion, in a stochastic form (\cref{def:dominance}) and a weaker form that constrains only the score quantile at the target level (\cref{def:qdominance}), and a nested-pooling calibration procedure that selects, for each mask, a pooling set from a fixed candidate family of masks with fewer modalities (\cref{sec:method}).
\item We prove that the procedure is training-conditionally valid at the nominal level for every mask simultaneously under quantile dominance, for any missingness mechanism, and robust to violations through a one-sided discrepancy that compares score distributions only between the relevant quantiles (\cref{thm:validity}).
\item We prove an oracle inequality for the over-coverage of every mask (\cref{thm:oracle}): the selected threshold is never worse than mask-wise (Mondrian) calibration and adapts to the best available bias--variance trade-off, without sample splitting.
\item We prove a two-point minimax lower bound (\cref{thm:lower}) showing that, uniformly over the dominance class, per-mask sharpness cannot beat the inverse square-root rate set by the number of calibration points carrying that exact mask, so the adaptivity of \cref{thm:oracle} is the appropriate target.
\item We study nested pooling empirically (\cref{sec:experiments}). On synthetic data with known score distributions, the bounds of \cref{thm:validity,thm:oracle} hold in every setting, and an informative missingness mechanism separates nested pooling from methods that re-mask calibration points. On the scores of a trained evidential multimodal classifier on three public benchmarks, we check the dominance conditions and compare coverage and prediction-set size with mask-wise calibration and with existing group-conditional and missing-data methods.
\end{enumerate}

\section{Setting}
\label{sec:setting}

This section fixes the statistical setting used throughout the paper. \Cref{sec:data} introduces the modality-presence masks, their inclusion order and the conformity scores, without any assumption on the missingness mechanism. \Cref{sec:coverage} defines the prediction sets and the training-conditional notion of mask-conditional validity that the calibration procedures are required to satisfy. \Cref{sec:dominanceclass} introduces the two dominance conditions on the score distributions that make pooling across nested masks possible, together with the discrepancies that measure departures from them.

\subsection{Data, masks and scores}
\label{sec:data}

Consider classification with label space $\mathcal{Y}$ and $M\ge 2$ modalities. The modality-presence mask $\bm{S}\in\Smask:=\{0,1\}^M\setminus\{\bm{0}\}$ records which modalities are observed, with $S_m=1$ if modality $m$ is present. We order masks componentwise,
\begin{equation}
\label{eq:order}
\bm{s}'\preceq\bm{s}\quad\Longleftrightarrow\quad s'_m\le s_m\ \text{ for all } m,
\end{equation}
so that, under \eqref{eq:order}, $\bm{s}'\preceq\bm{s}$ means that $\bm{s}'$ observes a subset of the modalities observed by $\bm{s}$. We write $\bm{s}'\prec\bm{s}$ when in addition $\bm{s}'\neq\bm{s}$, $|\bm{s}|:=\sum_m s_m$, and $\down\bm{s}:=\{\bm{s}'\in\Smask:\bm{s}'\preceq\bm{s}\}$ for the down-set of $\bm{s}$.

Let $(X,Y,\bm{S})\sim P$, where $X$ collects the observed modalities. A conformity score $r:\mathcal{X}\times\mathcal{Y}\times\Smask\to\R$ has been fitted on a separate training split and is held fixed; larger values indicate worse conformity. For instance, the evidential score of \citet{moayedikia2026conformal} is of this form. Write $R:=r(X,Y,\bm{S})$ and define, for each mask,
\begin{equation}
\label{eq:Fs}
\pi_{\bm{s}}:=P(\bm{S}=\bm{s})>0,\qquad F_{\bm{s}}(t):=P(R\le t\mid \bm{S}=\bm{s}),\qquad t\in\R .
\end{equation}
We use the conventions $F_{\bm{s}}(-\infty):=0$ and $F_{\bm{s}}(+\infty):=1$. Extending \eqref{eq:Fs} to sets of masks, for $A\subseteq\Smask$ let $\pi_A:=\sum_{\bm{s}'\in A}\pi_{\bm{s}'}$. The calibration sample $\cD=\{(X_i,Y_i,\bm{S}_i)\}_{i=1}^n$ and the test point $(X_{n+1},Y_{n+1},\bm{S}_{n+1})$ are i.i.d.\ from $P$, and $R_i:=r(X_i,Y_i,\bm{S}_i)$.

No assumption is made on how $\bm{S}$ depends on $(X,Y)$: the missingness mechanism is arbitrary. All distributional statements below concern the conditional laws $F_{\bm{s}}$ of the scores under the actual mechanism. Because the guarantees below are conditional on the mask, they continue to hold if the mask frequencies at deployment differ from $(\pi_{\bm{s}})$ while the laws $F_{\bm{s}}$ stay the same; this is the group-wise covariate shift under which marginal coverage requires reweighting \citep[Theorem~5.1]{bhattacharyya2024group}.

\subsection{Prediction sets and coverage}
\label{sec:coverage}

A calibration procedure outputs thresholds $\tauhat=(\tauhat_{\bm{s}})_{\bm{s}\in\Smask}$, measurable with respect to $\cD$, and the prediction set
\begin{equation}
\label{eq:set}
C(x,\bm{s}):=\{y\in\mathcal{Y}: r(x,y,\bm{s})\le\tauhat_{\bm{s}}\}.
\end{equation}
Because the test point is independent of $\cD$, the coverage of the set \eqref{eq:set} for mask $\bm{s}$ conditional on the calibration sample is
\begin{equation}
\label{eq:cov}
\mathrm{cov}_{\bm{s}}(\tauhat):=P\bigl(Y_{n+1}\in C(X_{n+1},\bm{S}_{n+1})\,\big|\,\bm{S}_{n+1}=\bm{s},\cD\bigr)=F_{\bm{s}}(\tauhat_{\bm{s}}).
\end{equation}

\begin{definition}[Training-conditional mask-conditional validity]
\label{def:validity}
Let $\alpha,\delta\in(0,1)$ and $\varepsilon\ge 0$. A calibration procedure is \emph{$(\varepsilon,\delta)$-MCV} for a class $\cP$ of distributions if, for every $P\in\cP$,
\begin{equation}
\label{eq:maskvalid}
P^n\Bigl(F_{\bm{s}}(\tauhat_{\bm{s}})\ge 1-\alpha-\varepsilon\ \text{ for all }\bm{s}\in\Smask\Bigr)\ge 1-\delta .
\end{equation}
\end{definition}

Requirement \eqref{eq:maskvalid} is the mask-conditional analogue of the $(E,\delta)$-validity of \citet[Section~3]{vovk2012conditional}, required simultaneously over all masks, and a training-conditional form of the mask-conditional validity (MCV) of \citet[Definition~5.2]{zaffran2023conformal}. It is stronger than the guarantee $P(Y_{n+1}\in C\mid\bm{S}_{n+1}=\bm{s})\ge 1-\alpha$ averaged over calibration draws, which Mondrian calibration attains \citep[Proposition~3]{vovk2012conditional} and which the methods of \citet[Corollary~1]{gibbs2025conformal} and \citet[Proposition~3.5]{fan2026beyond} attain for their respective groups. For a single group, split conformal prediction is training-conditionally valid with a slack of order $\sqrt{\log(1/\delta)/n}$ \citep[Proposition~2a]{vovk2012conditional}; see also \citet[Theorem~1]{bian2023training} and the two-sided bound of \citet[Proposition~2]{duchi2025few}. Such guarantees cannot be obtained for full conformal prediction or the jackknife+ without further assumptions \citep[Theorems~2--3]{bian2023training}; under algorithmic stability of the fitting algorithm, slightly inflated versions of both methods are training-conditionally valid \citep[Theorems~3.2 and~3.5]{liang2023algorithmic}. Conditioning on the full input instead of the mask is not a useful target: any procedure that is valid conditionally on the input for every distribution must include each label with probability at least $1-\alpha$ at almost every non-atomic input value \citep[Proposition~4]{vovk2012conditional}.

\subsection{The dominance class}
\label{sec:dominanceclass}

\begin{definition}[Nested stochastic dominance]
\label{def:dominance}
A distribution $P$ belongs to the \emph{dominance class} $\cP_{\down}$ if
\begin{equation}
\label{eq:dominance}
F_{\bm{s}'}(t)\le F_{\bm{s}}(t)\qquad\text{for all } t\in\R \text{ and all } \bm{s}'\preceq\bm{s}.
\end{equation}
Equivalently, under \eqref{eq:dominance} the score under a mask with fewer modalities is stochastically larger than the score under any mask that contains it. We write $\cP_{\down}^{\mathrm{c}}$ for the subclass in which every $F_{\bm{s}}$ is continuous.
\end{definition}

To measure departures from dominance and the bias incurred by pooling, define for $A\subseteq\Smask$ and $\bm{s}\in\Smask$ the one-sided discrepancies
\begin{equation}
\label{eq:disc}
\Delta^{+}_{A}(\bm{s}):=\max_{\bm{s}'\in A}\sup_{t\in\R}\bigl[F_{\bm{s}'}(t)-F_{\bm{s}}(t)\bigr]_{+},\qquad
\Delta^{-}_{A}(\bm{s}):=\max_{\bm{s}'\in A}\sup_{t\in\R}\bigl[F_{\bm{s}}(t)-F_{\bm{s}'}(t)\bigr]_{+}.
\end{equation}
If $P\in\cP_{\down}$ and $A\subseteq\down\bm{s}$, the first discrepancy in \eqref{eq:disc} vanishes, and the second equals the largest Kolmogorov--Smirnov distance between $F_{\bm{s}}$ and the members of $A$.

Validity at level $1-\alpha$ depends on the score distributions only through their behaviour around the $(1-\alpha)$-quantiles, which motivates a weaker condition. For each mask let
\begin{equation}
\label{eq:quantile}
q_{\bm{s}}:=\inf\{t\in\R:F_{\bm{s}}(t)\ge1-\alpha\}
\end{equation}
denote the $(1-\alpha)$-quantile of the score under mask $\bm{s}$.

\begin{definition}[Nested quantile dominance]
\label{def:qdominance}
A distribution $P$ belongs to the class $\cP_{\down}(\alpha)$ if the quantiles \eqref{eq:quantile} satisfy
\begin{equation}
\label{eq:qdominance}
q_{\bm{s}'}\ge q_{\bm{s}}\qquad\text{for all } \bm{s}'\preceq\bm{s}.
\end{equation}
\end{definition}

Condition \eqref{eq:dominance} implies \eqref{eq:qdominance}, so $\cP_{\down}\subseteq\cP_{\down}(\alpha)$ for every $\alpha$. The matching discrepancy restricts the comparison in \eqref{eq:disc} to the scores that lie between the quantiles of the pooled masks and that of $\bm{s}$. For $A\subseteq\Smask$ containing $\bm{s}$, let $t_A:=\min_{\bm{s}'\in A}q_{\bm{s}'}$ and
\begin{equation}
\label{eq:disclocal}
\Delta^{+}_{A,\alpha}(\bm{s}):=\max_{\bm{s}'\in A}\ \sup_{t\in[t_A,\,q_{\bm{s}})}\bigl[F_{\bm{s}'}(t)-F_{\bm{s}}(t)\bigr]_{+},
\end{equation}
with the supremum over an empty interval equal to zero. Clearly $\Delta^{+}_{A,\alpha}(\bm{s})\le\Delta^{+}_{A}(\bm{s})$. If $P\in\cP_{\down}(\alpha)$ and $A\subseteq\down\bm{s}$, then $t_A=q_{\bm{s}}$, the interval in \eqref{eq:disclocal} is empty and $\Delta^{+}_{A,\alpha}(\bm{s})=0$. \Cref{fig:dominance} illustrates the two conditions and the local discrepancy.

\begin{figure}[!htbp]
\centering
\resizebox{\linewidth}{!}{%
\begin{tikzpicture}[x=0.38cm,y=2.4cm,font=\footnotesize]
\begin{scope}
\draw[->,gray] (-3.5,0) -- (6.5,0) node[right]{$t$};
\draw[->,gray] (-3.5,0) -- (-3.5,1.12);
\node[left,gray] at (-3.5,1.03) {$1$};
\draw[dashed,gray] (-3.5,0.9) -- (6.5,0.9); \node[left,gray] at (-3.5,0.88) {$1-\alpha$};
\draw[cblue,thick,domain=-3.5:6.5,samples=80] plot (\x,{\Fl{\x}{0}{1}});
\draw[cgreen,thick,domain=-3.5:6.5,samples=80] plot (\x,{\Fl{\x}{1}{1}});
\draw[densely dotted,gray] (2.197,0) -- (2.197,0.9); \node[below,cblue] at (2.197,0) {$q_{\bm s}$};
\draw[densely dotted,gray] (3.197,0) -- (3.197,0.9); \node[below,cgreen] at (3.35,0) {$q_{\bm s'}$};
\node[cblue,anchor=west] at (-3.3,1.05) {$F_{\bm s}$};
\node[cgreen,anchor=west] at (-1.6,1.05) {$F_{\bm s'}$};
\node[align=center] at (1.5,-0.32) {(a) $\cP_\down$: $F_{\bm s'}\le F_{\bm s}$ everywhere};
\end{scope}
\begin{scope}[xshift=4.6cm]
\draw[->,gray] (-3.5,0) -- (6.5,0) node[right]{$t$};
\draw[->,gray] (-3.5,0) -- (-3.5,1.12);
\draw[dashed,gray] (-3.5,0.9) -- (6.5,0.9);
\draw[cblue,thick,domain=-3.5:6.5,samples=80] plot (\x,{\Fl{\x}{0}{1}});
\draw[cgreen,thick,domain=-3.5:6.5,samples=80] plot (\x,{\Fl{\x}{-0.3}{1.8}});
\fill[cred] (0.375,0.593) circle (1.3pt) node[above left,cred]{crossing};
\draw[densely dotted,gray] (2.197,0) -- (2.197,0.9); \node[below,cblue] at (2.197,0) {$q_{\bm s}$};
\draw[densely dotted,gray] (3.655,0) -- (3.655,0.9); \node[below,cgreen] at (3.8,0) {$q_{\bm s'}$};
\node[align=center] at (1.5,-0.32) {(b) $\cP_\down(\alpha)\setminus\cP_\down$: curves cross,\\ but $q_{\bm s'}\ge q_{\bm s}$};
\end{scope}
\begin{scope}[xshift=9.2cm]
\fill[cred!10] (0.958,0) rectangle (2.197,1.0);
\draw[->,gray] (-3.5,0) -- (6.5,0) node[right]{$t$};
\draw[->,gray] (-3.5,0) -- (-3.5,1.12);
\draw[dashed,gray] (-3.5,0.9) -- (6.5,0.9);
\draw[cblue,thick,domain=-3.5:6.5,samples=80] plot (\x,{\Fl{\x}{0}{1}});
\draw[cgreen,thick,domain=-3.5:6.5,samples=80] plot (\x,{\Fl{\x}{-0.8}{0.8}});
\draw[cred,thick,{Stealth[length=1.6mm]}-{Stealth[length=1.6mm]}] (0.958,0.723) -- (0.958,0.9);
\draw[cred,thin] (0.958,0.81) -- (3.0,0.55); \node[cred,anchor=west,fill=white,inner sep=1pt] at (3.0,0.55) {$\Delta^{+}_{A,\alpha}(\bm s)$};
\draw[densely dotted,gray] (2.197,0) -- (2.197,0.9); \node[below right,cblue,inner sep=1pt] at (2.1,0) {$q_{\bm s}$};
\draw[densely dotted,gray] (0.958,0) -- (0.958,0.723); \node[below left,cgreen,inner sep=1pt] at (1.05,0) {$t_A\!=\!q_{\bm s'}$};
\node[align=center] at (1.5,-0.32) {(c) violation: $q_{\bm s'}<q_{\bm s}$; gap\\ measured only on $[t_A,q_{\bm s})$};
\end{scope}
\end{tikzpicture}%
}
\caption{Score distribution functions of a mask $\bm s$ (blue) and a mask $\bm s'\prec\bm s$ with fewer modalities (green). (a)~Nested stochastic dominance (\cref{def:dominance}): the score with fewer modalities is stochastically larger. (b)~The curves cross, so \cref{def:dominance} fails, yet the $(1-\alpha)$-quantiles keep the order of \cref{def:qdominance}; near the quantiles $F_{\bm s'}\le F_{\bm s}$, which is the situation found on CMU-MOSEI with $\lambda=0.5$ in \cref{sec:realdominance}. (c)~Quantile dominance fails; when the pool is $A=\{\bm s,\bm s'\}$, the coverage loss allowed by \cref{thm:validity} is the largest gap $F_{\bm s'}-F_{\bm s}$ on the shaded window $[t_A,q_{\bm s})$, which is the local discrepancy \eqref{eq:disclocal}; differences outside the window do not count. Logistic distribution functions, for illustration.}
\label{fig:dominance}
\end{figure}

\begin{remark}[Relation to existing domination assumptions]
\label{rem:A4}
\citet[Assumption~A4]{zaffran2023conformal} assume that conditional quantiles of $Y\mid(X_{\mathrm{obs}},M)$ spread out as more covariates are missing, and combine it with MCAR missingness and $Y\perp\!\!\!\perp M\mid X$ \citep[Assumption~A3, Theorem~5.3]{zaffran2023conformal} to justify calibration on artificially masked points. \Cref{def:dominance,def:qdominance} instead constrain the score distributions of the fitted model under the actual masks. \Cref{def:qdominance} shares with Assumption~A4 the focus on quantiles, but concerns a single quantile of the conformity score rather than conditional quantiles of the response. Under missingness completely at random and $Y\perp\!\!\!\perp M\mid X$, the average conditional variance of the response is non-increasing as covariates are added \citep[Proposition~3.2]{zaffran2024predictive}, which supports the same intuition. Neither definition involves artificial masking or a restriction on the missingness mechanism, and both can be checked empirically on held-out data (\cref{sec:experiments}).
\end{remark}

\section{Nested-pooling calibration}
\label{sec:method}

\paragraph{Pooled quantiles.}
For $A\subseteq\Smask$ let $I_A:=\{i\le n:\bm{S}_i\in A\}$ and $n_A:=|I_A|$. For a level $\gamma>0$ let $\tauhat_A(\gamma)$ be the $\lceil\gamma n_A\rceil$-th smallest element of $\{R_i:i\in I_A\}$, with $\tauhat_A(\gamma):=+\infty$ if $n_A=0$ or $\gamma>1$.

\begin{figure}[!htbp]
\centering
\resizebox{\linewidth}{!}{%
\begin{tikzpicture}[
  m/.style={draw,rounded corners=2pt,fill=white,inner sep=3pt,font=\small},
  e/.style={gray!70,thin},
  x=1.45cm,y=1.35cm]
\node[m,very thick] (111) at (0,3) {$(1,1,1)$};
\node[m] (110) at (-1.6,2) {$(1,1,0)$};
\node[m] (101) at (0,2)    {$(1,0,1)$};
\node[m] (011) at (1.6,2)  {$(0,1,1)$};
\node[m] (100) at (-1.6,1) {$(1,0,0)$};
\node[m] (010) at (0,1)    {$(0,1,0)$};
\node[m] (001) at (1.6,1)  {$(0,0,1)$};
\foreach \a/\b in {111/110,111/101,111/011,110/100,110/010,101/100,101/001,011/010,011/001}
  \draw[e] (\a) -- (\b);
\begin{scope}[on background layer]
\node[fit=(111)(110)(011)(100)(001),draw=cblue!60,fill=cblue!4,rounded corners=8pt,inner sep=9pt] (A2) {};
\node[fit=(111)(110)(011),draw=cblue!80,fill=cblue!9,rounded corners=7pt,inner sep=5pt] (A1) {};
\node[fit=(111),draw=cblue,fill=cblue!18,rounded corners=5pt,inner sep=2pt] (A0) {};
\end{scope}
\node[font=\footnotesize,text=cblue,anchor=west] (L0) at (2.75,3.15) {$A_0(\bm s)=\{\bm s\}$}; \draw[cblue,thin] (L0.west) -- (A0.north east);
\node[font=\footnotesize,text=cblue,anchor=west] (L1) at (2.75,2.45) {$A_1(\bm s)$}; \draw[cblue,thin] (L1.west) -- (A1.east|-L1.west);
\node[font=\footnotesize,text=cblue,anchor=west] (L2) at (2.75,1.2) {$A_2(\bm s)=\down\bm s$}; \draw[cblue,thin] (L2.west) -- (A2.east|-L2.west);
\draw[-{Stealth[length=2mm]},cgreen,thick] (-3.35,3) -- (-3.35,1) node[midway,left,font=\footnotesize,align=right,text=cgreen]{pool from masks\\with fewer\\modalities};
\node[font=\footnotesize,text=cgrey,anchor=east] at (-2.25,3) {$|\bm s|=3$};
\node[font=\footnotesize,text=cgrey,anchor=east] at (-2.25,2) {$|\bm s'|=2$};
\node[font=\footnotesize,text=cgrey,anchor=east] at (-2.25,1) {$|\bm s'|=1$};
\end{tikzpicture}%
}
\caption{Masks for $M=3$ modalities, ordered by inclusion \eqref{eq:order} (an edge joins $\bm s'\prec\bm s$ with $|\bm s|-|\bm s'|=1$). The shaded sets are the depth-chain candidates $A_0(\bm s)\subset A_1(\bm s)\subset A_2(\bm s)$ of \eqref{eq:chain} for the full mask $\bm s=(1,1,1)$; nested pooling selects one of them by \eqref{eq:lpc}. Every candidate lies in the down-set $\down\bm s$: a mask borrows calibration points only from masks with fewer modalities. The chain of any other mask is built in the same way inside its own down-set.}
\label{fig:lattice}
\end{figure}
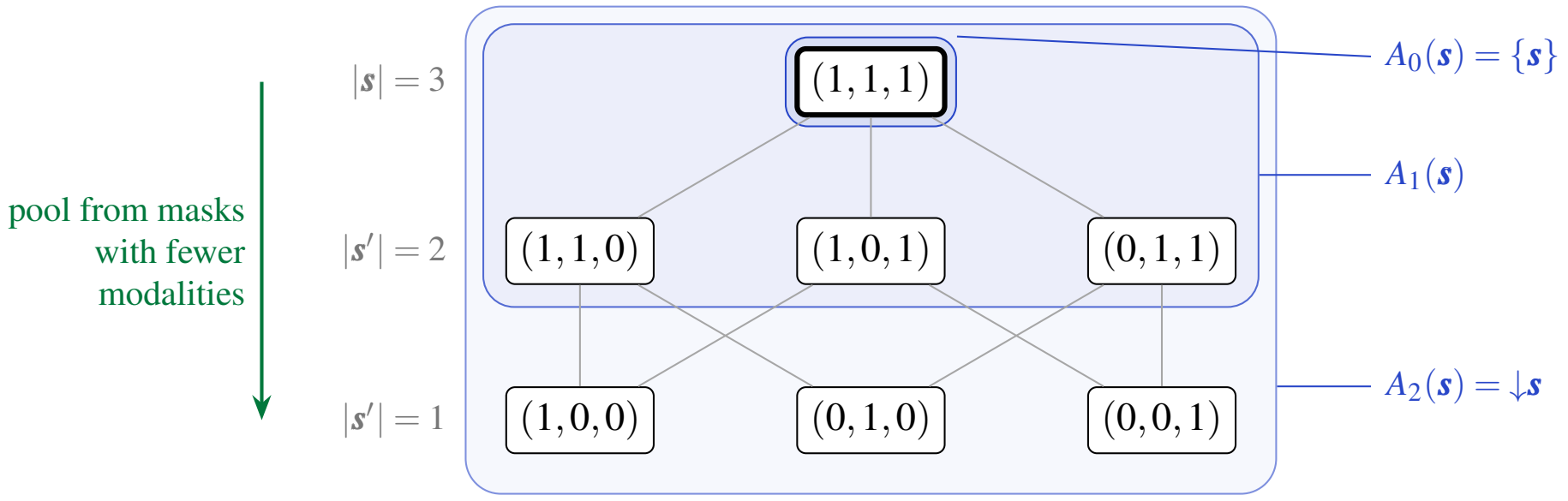

\paragraph{Candidate families.}
For each $\bm{s}\in\Smask$ fix, before seeing the data, a finite family $\cA(\bm{s})$ of subsets of $\down\bm{s}$, each containing $\bm{s}$, and with $\{\bm{s}\}\in\cA(\bm{s})$. Let $K:=\sum_{\bm{s}\in\Smask}|\cA(\bm{s})|$. A canonical choice is the \emph{depth chain}
\begin{equation}
\label{eq:chain}
A_k(\bm{s}):=\{\bm{s}'\in\down\bm{s}:\ |\bm{s}|-|\bm{s}'|\le k\},\qquad k=0,1,\dots,|\bm{s}|-1,
\end{equation}
The chain \eqref{eq:chain} has $A_0(\bm{s})=\{\bm{s}\}$, $|\cA(\bm{s})|=|\bm{s}|\le M$ and $\log K\le \log M+M\log 2$. \Cref{fig:lattice} shows the chain of the full mask for $M=3$.

\paragraph{Procedure.}
Given $\alpha,\delta\in(0,1)$, set for every $A$ with $n_A\ge1$
\begin{equation}
\label{eq:slack}
\varepsilon_A:=\sqrt{\frac{\log(K/\delta)}{2\,n_A}},\qquad \gamma_A:=1-\alpha+\varepsilon_A,
\end{equation}
with the convention $\varepsilon_A:=+\infty$ and $\gamma_A:=+\infty$ when $n_A=0$, so that $\tauhat_A(\gamma_A)=+\infty$ for such $A$. Define the nested-pooling threshold and selected pooling set
\begin{equation}
\label{eq:lpc}
\tauhat_{\bm{s}}:=\min_{A\in\cA(\bm{s})}\tauhat_A(\gamma_A),\qquad \widehat{A}(\bm{s})\in\argmin_{A\in\cA(\bm{s})}\tauhat_A(\gamma_A).
\end{equation}
The singleton $\{\bm{s}\}$ gives the training-conditional version of Mondrian calibration, so \eqref{eq:lpc} can only lower that threshold. The selection uses the same calibration data as the thresholds; validity of the selection is handled by a union bound over the $K$ candidates rather than by sample splitting, in contrast with the clustering step of \citet[Section~2.1]{ding2023class}. Inflating the level is the standard route to training-conditional guarantees \citep[Proposition~2a]{vovk2012conditional}, and replacing Hoeffding's inequality by the exact binomial tail gives a sharper inflation \citep[Proposition~2b]{vovk2012conditional}; for a single sample of identically distributed scores, \citet[Theorem~1]{park2020pac} calibrate the level with such a binomial tail.

\section{Main results}
\label{sec:results}

This section states the guarantees for nested-pooling calibration; all proofs are given in \cref{sec:proofs}. \Cref{sec:validity} establishes training-conditional validity for every mask simultaneously under quantile dominance, with an explicit loss when the condition fails. \Cref{sec:sharpness} bounds the over-coverage of every mask by an oracle inequality that compares the data-driven choice of pooling set with the best fixed choice. \Cref{sec:lower} gives minimax lower bounds, first without structure and then over the dominance class, which show which parts of the upper bounds can and cannot be improved.

\subsection{Validity}
\label{sec:validity}

\begin{theorem}[Mask-conditional validity of nested pooling]
\label{thm:validity}
Let $P$ be any distribution with $\pi_{\bm{s}}>0$ for all $\bm{s}$, and let $\tauhat$ be given by \eqref{eq:lpc}. With probability at least $1-\delta$ over $\cD$, simultaneously for all $\bm{s}\in\Smask$,
\begin{equation}
\label{eq:validity}
F_{\bm{s}}(\tauhat_{\bm{s}})\ \ge\ 1-\alpha-\Delta^{+}_{\widehat{A}(\bm{s}),\alpha}(\bm{s})\ \ge\ 1-\alpha-\max_{A\in\cA(\bm{s})}\Delta^{+}_{A,\alpha}(\bm{s}).
\end{equation}
In particular, the procedure is $(0,\delta)$-MCV over $\cP_{\down}(\alpha)$, and hence over $\cP_{\down}$.
\end{theorem}

The guarantee holds at the nominal level $1-\alpha$, with the finite-sample price paid through the inflated levels $\gamma_A$. Under quantile dominance \eqref{eq:qdominance}, a mask can borrow calibration points from every mask with fewer modalities without losing validity, whatever the missingness mechanism. When the condition fails, the loss in coverage is bounded by \eqref{eq:disclocal} (\cref{fig:dominance}c), which ignores how the score distributions compare away from the relevant quantiles.

\subsection{Sharpness and adaptivity}
\label{sec:sharpness}

\begin{theorem}[Oracle inequality for over-coverage]
\label{thm:oracle}
Suppose that $F_{\bm{s}'}$ is continuous for every $\bm{s}'\in\Smask$. With probability at least $1-2\delta$ over $\cD$, \eqref{eq:validity} holds and, simultaneously for all $\bm{s}\in\Smask$,
\begin{equation}
\label{eq:oracle}
F_{\bm{s}}(\tauhat_{\bm{s}})\ \le\ 1-\alpha+\min_{A\in\cA(\bm{s})}\Bigl\{\,2\varepsilon_A+\Delta^{-}_A(\bm{s})\Bigr\}.
\end{equation}
\end{theorem}

The two terms in \eqref{eq:oracle} are a variance term, which decreases with the pooled sample size $n_A$, and a pooling bias, which grows as masks with fewer modalities are added. Taking $A=\{\bm{s}\}$ shows that the over-coverage is never worse than $2\varepsilon_{\{\bm{s}\}}=\sqrt{2\log(K/\delta)/n_{\bm{s}}}$, the training-conditional rate of mask-wise calibration \citep[Proposition~2a]{vovk2012conditional} up to the factor $\log K$.

\begin{corollary}[Population form]
\label{cor:population}
Under the conditions of \cref{thm:oracle}, with probability at least $1-2\delta-\sum_{\bm{s}}\sum_{A\in\cA(\bm{s})}e^{-n\pi_A/8}$, for all $\bm{s}\in\Smask$,
\begin{equation}
\label{eq:population}
1-\alpha-\max_{A\in\cA(\bm{s})}\Delta^{+}_{A,\alpha}(\bm{s})\ \le\ F_{\bm{s}}(\tauhat_{\bm{s}})\ \le\ 1-\alpha+\min_{A\in\cA(\bm{s})}\Bigl\{2\sqrt{\frac{\log(K/\delta)}{n\,\pi_A}}+\Delta^{-}_A(\bm{s})\Bigr\}.
\end{equation}
\end{corollary}

Under dominance, \eqref{eq:population} shows that mask $\bm{s}$ attains two-sided accuracy $\varepsilon$ as soon as some candidate $A\in\cA(\bm{s})$ satisfies $\Delta^{-}_A(\bm{s})\le\varepsilon/2$ and $n\pi_A\ge 16\log(K/\delta)/\varepsilon^{2}$. The same bound applied to mask-wise calibration needs $n\pi_{\bm{s}}\ge 16\log(K/\delta)/\varepsilon^{2}$ for every mask, which under uniform mask frequencies means $n\gtrsim 2^{M}\log(K/\delta)/\varepsilon^{2}$.

\subsection{Lower bounds}
\label{sec:lower}

The first lower bound requires no structure and follows from existing work.

\begin{remark}[Unstructured lower bound]
\label{rem:areces}
Take the mask as the covariate and the class of all $\{\pm1\}$-valued functions of the mask as witnesses, which has VC dimension $|\Smask|=2^M-1$. The construction of \citet[Theorem~1 and Appendix~B.2]{areces2024two} places the covariate uniformly on the shattered points and perturbs each point's conditional score density independently. It shows that the expected average over masks of $|F_{\bm{s}}(\tauhat_{\bm{s}})-(1-\alpha)|$ is at least of order $\sqrt{(2^M-1)\,\alpha(1-\alpha)/n}$ for any threshold estimator, once $n\gtrsim(2^M-1)/(\alpha(1-\alpha))$. Without structure, the exponential dependence on $M$ is therefore unavoidable. In the same spirit, \citet[Theorem~2.3]{zaffran2024predictive} show that a procedure that is mask-conditionally valid for every distribution must return uninformative sets with probability close to $1-\alpha$ for masks whose probability is small relative to $n^{-1/2}$.
\end{remark}

The perturbations in that construction move each mask's score distribution independently and in either direction, so they leave $\cP_{\down}$. The next result shows that imposing dominance still does not improve worst-case sharpness for an individual mask.

\begin{theorem}[Minimax lower bound under dominance]
\label{thm:lower}
Fix $\alpha\in(0,1)$, a mask $\bm{s}\in\Smask$ and mask probabilities $(\pi_{\bm{s}'})_{\bm{s}'\in\Smask}$ with $\pi_{\bm{s}}>0$. Let
\begin{equation}
\label{eq:n0}
\zeta_{\max}(\alpha):=\min\Bigl\{\tfrac{\alpha}{2},\ 1-\alpha,\ \sqrt{1-\alpha}-(1-\alpha)\Bigr\},\qquad n_0(\alpha):=\frac{\alpha(1-\alpha)}{4\,\zeta_{\max}(\alpha)^2}.
\end{equation}
If $n\pi_{\bm{s}}\ge n_0(\alpha)$, with $n_0(\alpha)$ as in \eqref{eq:n0}, then for every threshold $\tauhat_{\bm{s}}$ that is a measurable function of $\cD$,
\begin{equation}
\label{eq:lower}
\sup_{P\in\cP_{\down}^{\mathrm{c}}}\ \E_{P}\bigl|F_{\bm{s}}(\tauhat_{\bm{s}})-(1-\alpha)\bigr|\ \ge\ \frac{1}{16}\sqrt{\frac{\alpha(1-\alpha)}{n\,\pi_{\bm{s}}}},
\end{equation}
where the supremum is over distributions in $\cP_{\down}^{\mathrm{c}}$ with the given mask probabilities.
\end{theorem}

Because $\cP^{\mathrm{c}}_{\down}\subseteq\cP_{\down}(\alpha)$, the bound \eqref{eq:lower} also holds with the supremum taken over the continuous members of $\cP_{\down}(\alpha)$. Combined with the case $A=\{\bm{s}\}$ of \cref{cor:population}, the bound \eqref{eq:lower} shows that $(n\pi_{\bm{s}})^{-1/2}$ is the minimax rate of per-mask sharpness over $\cP_{\down}$, up to logarithmic factors. Dominance thus yields validity without any loss in the coverage level (\cref{thm:validity}), but improves sharpness only for distributions in which a large pooling set has small discrepancy $\Delta^{-}_A(\bm{s})$, and \cref{thm:oracle} adapts to such distributions. Whether this adaptivity is itself minimax optimal is discussed in \cref{sec:discussion}.

\section{Proofs}
\label{sec:proofs}

Throughout, let $\cG:=\sigma(\bm{S}_1,\dots,\bm{S}_n)$. Since the triples $(X_i,Y_i,\bm{S}_i)$ are i.i.d., conditionally on $\cG$ the scores $R_1,\dots,R_n$ are independent with $R_i\sim F_{\bm{S}_i}$. For $A$ with $n_A\ge1$ define the $\cG$-measurable mixture
\begin{equation}
\label{eq:mixture}
\Fbar_A(t):=\frac{1}{n_A}\sum_{i\in I_A}F_{\bm{S}_i}(t).
\end{equation}
Because the mixture \eqref{eq:mixture} averages the members of $A$, for every $t$ and every $\bm{s}$,
\begin{equation}
\label{eq:sandwich}
F_{\bm{s}}(t)-\Delta^{-}_A(\bm{s})\ \le\ \Fbar_A(t)\ \le\ F_{\bm{s}}(t)+\Delta^{+}_A(\bm{s}).
\end{equation}

\begin{lemma}[Concentration of pooled quantiles]
\label{lem:conc}
Fix $A$ with $n_A\ge1$, a level $\gamma\in(0,1]$ and $\eta>0$. Conditionally on $\cG$,
\begin{enumerate}[label=(\alph*)]
\item if $\gamma>1-\alpha$, then $\Prob\bigl(\Fbar_A(\tauhat_A(\gamma))<1-\alpha\mid\cG\bigr)\le\exp\bigl(-2n_A(\gamma-1+\alpha)^2\bigr)$;
\item if $F_{\bm{s}'}$ is continuous for all $\bm{s}'\in A$, then $\Prob\bigl(\Fbar_A(\tauhat_A(\gamma))>\gamma+\eta\mid\cG\bigr)\le\exp(-2n_A\eta^2)$.
\end{enumerate}
\end{lemma}

\begin{proof}
Let $k:=\lceil\gamma n_A\rceil\le n_A$.

(a) Let $t^\ast:=\inf\{t:\Fbar_A(t)\ge1-\alpha\}$, which is finite because $\Fbar_A$ is a distribution function. By right-continuity $\Fbar_A(t^\ast)\ge1-\alpha$, so $\Fbar_A(\tauhat_A(\gamma))<1-\alpha$ forces $\tauhat_A(\gamma)<t^\ast$, which means that at least $k$ of the scores $\{R_i\}_{i\in I_A}$ lie strictly below $t^\ast$. Let $N:=\sum_{i\in I_A}\one\{R_i<t^\ast\}$. Conditionally on $\cG$ this is a sum of independent indicators with $\E[N\mid\cG]=n_A\Fbar_A(t^\ast-)\le n_A(1-\alpha)$, because $\Fbar_A(t)<1-\alpha$ for every $t<t^\ast$. Since $k\ge\gamma n_A$, Hoeffding's inequality \citep{hoeffding1963probability} gives the bound in \eqref{eq:hoeff},
\begin{equation}
\label{eq:hoeff}
\Prob(N\ge k\mid\cG)\le\Prob\bigl(N-\E[N\mid\cG]\ge n_A(\gamma-1+\alpha)\mid\cG\bigr)\le\exp\bigl(-2n_A(\gamma-1+\alpha)^2\bigr).
\end{equation}

(b) If $\gamma+\eta\ge1$ the event is empty. Otherwise $\Fbar_A$ is continuous, so $u:=\sup\{t:\Fbar_A(t)\le\gamma+\eta\}$ satisfies $\Fbar_A(u)=\gamma+\eta$. The event $\Fbar_A(\tauhat_A(\gamma))>\gamma+\eta$ forces $\tauhat_A(\gamma)>u$, so at most $k-1<\gamma n_A$ scores are at most $u$. With $N':=\sum_{i\in I_A}\one\{R_i\le u\}$ and $\E[N'\mid\cG]=n_A(\gamma+\eta)$, Hoeffding's inequality gives $\Prob(N'<\gamma n_A\mid\cG)\le\exp(-2n_A\eta^2)$.
\end{proof}

The argument in part~(a) follows the proof of \citet[Proposition~2a]{vovk2012conditional}, extended from i.i.d.\ scores to independent scores with different distributions, which is what pooling across masks produces.

\begin{proof}[Proof of \cref{thm:validity}]
Call a pair $(\bm{s},A)$ with $A\in\cA(\bm{s})$ \emph{active} if $n_A\ge1$ and $\gamma_A\le1$. For an inactive pair, $\tauhat_A(\gamma_A)=+\infty$, so $F_{\bm{s}}(\tauhat_A(\gamma_A))=1\ge1-\alpha-\Delta^{+}_{A,\alpha}(\bm{s})$ directly. For each active pair, \cref{lem:conc}(a) with $\gamma=\gamma_A$ bounds the conditional failure probability by $\exp(-2n_A\varepsilon_A^2)=\delta/K$, using \eqref{eq:slack}. A union bound over at most $K$ active pairs shows that, conditionally on $\cG$ and hence unconditionally, with probability at least $1-\delta$,
\begin{equation}
\label{eq:goodevent}
\Fbar_A\bigl(\tauhat_A(\gamma_A)\bigr)\ge1-\alpha\qquad\text{for all active pairs }(\bm{s},A).
\end{equation}
Fix an active pair $(\bm{s},A)$, write $\tau:=\tauhat_A(\gamma_A)$, which is finite, and work on the event \eqref{eq:goodevent}. If $F_{\bm{s}}(\tau)\ge1-\alpha$ there is nothing to prove. Otherwise $\tau<q_{\bm{s}}$ by the definition \eqref{eq:quantile}. Moreover $\tau\ge t_A$: if $\tau<t_A$, then $\tau<q_{\bm{S}_i}$ and hence $F_{\bm{S}_i}(\tau)<1-\alpha$ for every $i\in I_A$, so that $\Fbar_A(\tau)<1-\alpha$ by \eqref{eq:mixture}, contradicting \eqref{eq:goodevent}. Therefore $\tau\in[t_A,q_{\bm{s}})$, and since $\Fbar_A(\tau)-F_{\bm{s}}(\tau)$ is an average of the differences $F_{\bm{S}_i}(\tau)-F_{\bm{s}}(\tau)$ over $\bm{S}_i\in A$, the definition \eqref{eq:disclocal} gives
\begin{equation}
\label{eq:localstep}
F_{\bm{s}}(\tau)\ \ge\ \Fbar_A(\tau)-\max_{\bm{s}'\in A}\bigl[F_{\bm{s}'}(\tau)-F_{\bm{s}}(\tau)\bigr]_{+}\ \ge\ 1-\alpha-\Delta^{+}_{A,\alpha}(\bm{s}).
\end{equation}
By \eqref{eq:localstep} and the trivial bound for inactive pairs, $F_{\bm{s}}(\tauhat_A(\gamma_A))\ge1-\alpha-\Delta^{+}_{A,\alpha}(\bm{s})$ for every candidate $A$, and in particular for $A=\widehat{A}(\bm{s})$, for which $\tauhat_A(\gamma_A)=\tauhat_{\bm{s}}$. This proves \eqref{eq:validity}. Under $\cP_{\down}(\alpha)$, every $A\in\cA(\bm{s})$ is contained in $\down\bm{s}$, so $\Delta^{+}_{A,\alpha}(\bm{s})=0$.
\end{proof}

\begin{proof}[Proof of \cref{thm:oracle}]
Apply \cref{lem:conc}(b) with $\gamma=\gamma_A$ and $\eta=\varepsilon_A$ to every active pair $(\bm{s},A)$, as defined in the proof of \cref{thm:validity}, and combine with the event of that theorem. A union bound shows that, with probability at least $1-2\delta$, \eqref{eq:validity} holds and $\Fbar_A(\tauhat_A(\gamma_A))\le1-\alpha+2\varepsilon_A$ for all active pairs. For an inactive pair, either $n_A=0$ and $\varepsilon_A=+\infty$, or $\gamma_A>1$, so that $\varepsilon_A>\alpha$ and $1-\alpha+2\varepsilon_A>1$; in both cases the bound below is trivial. Fix $\bm{s}$ and any active $A\in\cA(\bm{s})$. By \eqref{eq:lpc}, $\tauhat_{\bm{s}}\le\tauhat_A(\gamma_A)$, and $F_{\bm{s}}$ is non-decreasing, so by the left inequality in \eqref{eq:sandwich} we obtain the chain \eqref{eq:oraclechain},
\begin{equation}
\label{eq:oraclechain}
F_{\bm{s}}(\tauhat_{\bm{s}})\le F_{\bm{s}}\bigl(\tauhat_A(\gamma_A)\bigr)\le\Fbar_A\bigl(\tauhat_A(\gamma_A)\bigr)+\Delta^{-}_A(\bm{s})\le1-\alpha+2\varepsilon_A+\Delta^{-}_A(\bm{s}).
\end{equation}
Minimising the right-hand side of \eqref{eq:oraclechain} over $A$ gives \eqref{eq:oracle}.
\end{proof}

\begin{proof}[Proof of \cref{cor:population}]
Since $n_A\sim\mathrm{Bin}(n,\pi_A)$, the multiplicative Chernoff bound gives $P(n_A<n\pi_A/2)\le e^{-n\pi_A/8}$. On the event $n_A\ge n\pi_A/2$, we have $2\varepsilon_A\le2\sqrt{\log(K/\delta)/(n\pi_A)}$. A union bound over the pairs $(\bm{s},A)$ combined with \cref{thm:oracle} gives the claim.
\end{proof}

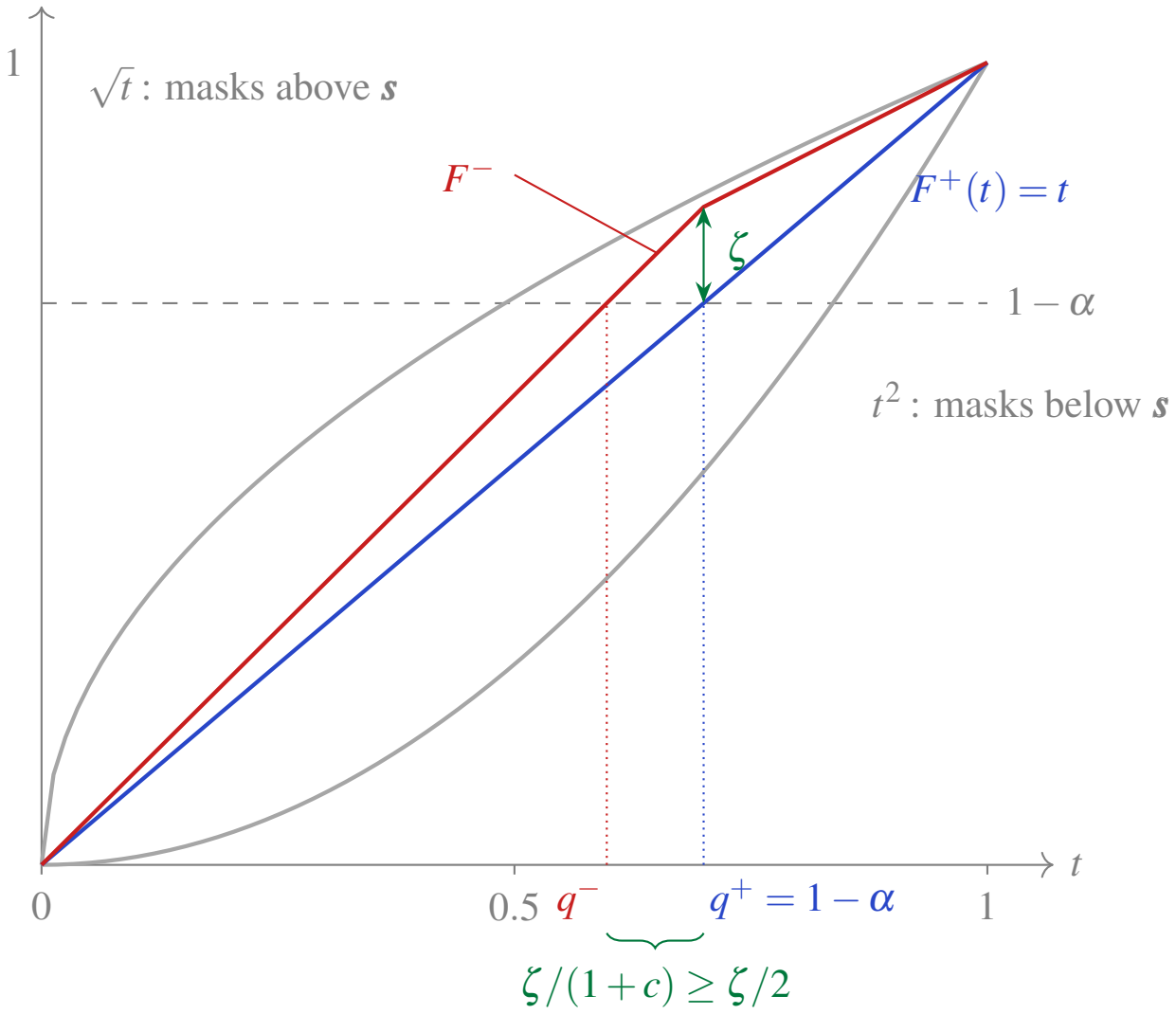
\begin{figure}[!htbp]
\centering
\begin{tikzpicture}[x=6.6cm,y=5.6cm,font=\footnotesize]
\draw[->,gray] (0,0) -- (1.07,0) node[right]{$t$};
\draw[->,gray] (0,0) -- (0,1.07);
\foreach \v in {0,0.5,1}{\draw[gray] (\v,0) -- (\v,-0.012) node[below]{$\v$};}
\node[left,gray] at (0,1) {$1$};
\draw[dashed,gray] (0,0.7) -- (1,0.7) node[right]{$1-\alpha$};
\draw[gray!70,thick,domain=0:1,samples=60] plot (\x,{\x*\x});
\draw[gray!70,thick,domain=0:1,samples=80] plot (\x,{sqrt(\x)});
\node[gray,anchor=west] at (0.86,0.58) {$t^2$\,: masks below $\bm s$};
\node[gray,anchor=west] at (0.03,0.97) {$\sqrt t$\,: masks above $\bm s$};
\draw[cblue,thick] (0,0) -- (1,1);
\node[cblue,anchor=west] at (0.9,0.84) {$F^{+}(t)=t$};
\draw[cred,thick] (0,0) -- (0.7,0.82) -- (1,1);
\node[cred,anchor=east] (Fm) at (0.5,0.86) {$F^{-}$}; \draw[cred,thin] (Fm.east) -- (0.65,0.763);
\draw[densely dotted,cred] (0.5976,0) -- (0.5976,0.7);
\draw[densely dotted,cblue] (0.7,0) -- (0.7,0.7);
\node[below left,cred,inner sep=1pt] at (0.6,-0.01) {$q^{-}$};
\node[below right,cblue,inner sep=1pt] at (0.7,-0.01) {$q^{+}=1-\alpha$};
\draw[decorate,decoration={brace,amplitude=3pt,mirror},cgreen] (0.5976,-0.085) -- (0.7,-0.085) node[midway,below=3pt,cgreen,align=center]{$\zeta/(1+c)\ge\zeta/2$};
\draw[cgreen,{Stealth[length=1.5mm]}-{Stealth[length=1.5mm]}] (0.7,0.7) -- (0.7,0.82);
\node[cgreen,anchor=west] at (0.705,0.765) {$\zeta$};
\end{tikzpicture}
\caption{The two-point construction in the proof of \cref{thm:lower}, drawn for $\alpha=0.3$ and $\zeta=0.12$. Masks below, above and incomparable with $\bm s$ have the fixed laws $t^2$, $\sqrt t$ and $t$ of \eqref{eq:construction}; the law of $\bm s$ is either $F^{+}(t)=t$ or $F^{-}$ with density \eqref{eq:density}. Both choices lie between $t^2$ and $\sqrt t$, so both distributions belong to $\cP^{\mathrm c}_\down$. Their $(1-\alpha)$-quantiles differ by $\zeta/(1+c)$ with $c=\zeta/(1-\alpha)$, so every threshold misses level $1-\alpha$ by at least $\zeta/4$ under one of them; the two distributions differ only on mask $\bm s$, so only the calibration points carrying $\bm s$ can tell them apart.}
\label{fig:lowerbound}
\end{figure}

\begin{proof}[Proof of \cref{thm:lower}]
\emph{Construction.} Let $\mathcal{Y}=\{1,2\}$, let $X\in[0,1]$ be a scalar covariate, let $Y=1$ almost surely, and let $r(x,y,\bm{s}):=x$. Then $R=X$ and the coverage event is $\{X_{n+1}\le\tauhat_{\bm{S}_{n+1}}\}$. Draw $\bm{S}$ from the given mask probabilities, and given $\bm{S}=\bm{s}'$ draw $X$ from a distribution function $F_{\bm{s}'}$ on $[0,1]$ chosen as in \eqref{eq:construction},
\begin{equation}
\label{eq:construction}
F_{\bm{s}'}(t)=\begin{cases}
t^2, & \bm{s}'\prec\bm{s},\\
\sqrt{t}, & \bm{s}\prec\bm{s}',\\
t, & \bm{s}' \text{ incomparable with } \bm{s},
\end{cases}
\qquad t\in[0,1],
\end{equation}
and $F_{\bm{s}}\in\{F^{+},F^{-}\}$, where $F^{+}(t)=t$ and $F^{-}$ has the density in \eqref{eq:density},
\begin{equation}
\label{eq:density}
f^{-}(t)=\Bigl(1+\tfrac{\zeta}{1-\alpha}\Bigr)\one\{t\le1-\alpha\}+\Bigl(1-\tfrac{\zeta}{\alpha}\Bigr)\one\{t>1-\alpha\},\qquad
\zeta:=\sqrt{\frac{\alpha(1-\alpha)}{4n\pi_{\bm{s}}}}.
\end{equation}
The perturbation \eqref{eq:density} is the one used by \citet[Appendix~B.2]{areces2024two}, applied to a single mask. By \eqref{eq:n0}, the condition $n\pi_{\bm{s}}\ge n_0(\alpha)$ is equivalent to $\zeta\le\zeta_{\max}(\alpha)$. In particular $\zeta\le\alpha/2$, so $f^{-}\ge1/2$ on $(1-\alpha,1]$, and $F^{-}(1)=1$. \Cref{fig:lowerbound} draws the construction.

\emph{Membership in $\cP^{\mathrm{c}}_{\down}$.} All distribution functions in \eqref{eq:construction} and \eqref{eq:density} are continuous. Write $L$, $U$ and $I$ for the masks strictly below, strictly above and incomparable with $\bm{s}$. An incomparable mask cannot lie below a mask in $L$, since it would then lie below $\bm{s}$; nor above a mask in $U$, since it would then lie above $\bm{s}$. Apart from pairs within $L$ or within $U$, which have identical laws, the ordered pairs $\bm{s}_1\prec\bm{s}_2$ are therefore of six types:
\begin{itemize}
\item $L\prec\{\bm{s}\}$ and $\{\bm{s}\}\prec U$, which require $t^2\le F^{\pm}(t)\le\sqrt t$;
\item $L\prec I$, which requires $t^2\le t$;
\item $I\prec U$, which requires $t\le\sqrt t$;
\item $L\prec U$, which requires $t^2\le\sqrt t$;
\item $I\prec I$, which holds with equality.
\end{itemize}
Since $t^2\le t\le\sqrt t$ on $[0,1]$, it remains to check $t^2\le F^{\pm}(t)\le\sqrt{t}$. For $F^{+}$ the inequalities are immediate. For $F^{-}$, write $c:=\zeta/(1-\alpha)$.
\begin{itemize}
\item On $[0,1-\alpha]$, $F^{-}(t)=(1+c)t\ge t\ge t^2$, and $(1+c)t\le\sqrt t$ holds whenever $t\le(1+c)^{-2}$. This holds for all $t\le1-\alpha$ because $\zeta\le\sqrt{1-\alpha}-(1-\alpha)$ is equivalent to $1-\alpha\le(1+c)^{-2}$.
\item On $(1-\alpha,1]$, $F^{-}$ is the chord joining $(1-\alpha,1-\alpha+\zeta)$ to $(1,1)$. It lies above the chord of $t\mapsto t$ between the same abscissae, hence above $t\ge t^2$. It lies below the chord of the concave function $\sqrt t$, hence below $\sqrt t$, because $1-\alpha+\zeta\le\sqrt{1-\alpha}$.
\end{itemize}

\emph{Separation.} Let $d_{\pm}(\tau):=|F^{\pm}(\tau)-(1-\alpha)|$ for $\tau\in[-\infty,+\infty]$. The $(1-\alpha)$-quantile of $F^{-}$ is $q^{-}=(1-\alpha)/(1+c)$, and $c\le1$ because $\zeta\le1-\alpha$. We show that $d_+(\tau)+d_-(\tau)\ge\zeta/2$ for all $\tau$.
\begin{itemize}
\item If $\tau\le q^{-}$: $d_+(\tau)\ge1-\alpha-q^{-}=\zeta/(1+c)\ge\zeta/2$.
\item If $q^{-}<\tau\le1-\alpha$: $d_+(\tau)+d_-(\tau)=(1-\alpha-\tau)+((1+c)\tau-(1-\alpha))=c\tau\ge cq^{-}=\zeta/(1+c)\ge\zeta/2$.
\item If $\tau>1-\alpha$: $d_-(\tau)\ge F^{-}(1-\alpha)-(1-\alpha)=\zeta$.
\end{itemize}

\emph{Indistinguishability.} Let $P^{\pm}$ be the laws of one observation under the two choices. They differ only on $\{\bm{S}=\bm{s}\}$. With $H^2(P,Q):=\int(\sqrt{dP}-\sqrt{dQ})^2$, using $|\sqrt{1+x}-1|\le|x|$ for $x\ge-1$, we obtain \eqref{eq:hellinger},
\begin{equation}
\label{eq:hellinger}
\begin{aligned}
H^2(P^{+},P^{-})&=\pi_{\bm{s}}\Bigl[(1-\alpha)\bigl(\sqrt{1+c}-1\bigr)^2+\alpha\Bigl(\sqrt{1-\tfrac{\zeta}{\alpha}}-1\Bigr)^2\Bigr]\\
&\le\pi_{\bm{s}}\Bigl(\frac{\zeta^2}{1-\alpha}+\frac{\zeta^2}{\alpha}\Bigr)=\frac{\pi_{\bm{s}}\zeta^2}{\alpha(1-\alpha)}.
\end{aligned}
\end{equation}
The bound \eqref{eq:hellinger} matches the one in \citet[Appendix~B.2]{areces2024two} with $\pi_{\bm{s}}$ in place of their $1/d$. For product measures $H^2((P^{+})^{n},(P^{-})^{n})\le nH^2(P^{+},P^{-})$, and $\TV\le H$, so $\TV\bigl((P^{+})^{n},(P^{-})^{n}\bigr)\le\sqrt{n\pi_{\bm{s}}\zeta^2/(\alpha(1-\alpha))}=1/2$ by the choice of $\zeta$.

\emph{Le Cam's two-point argument.} For any measurable $\tauhat_{\bm{s}}$, the inequalities in \eqref{eq:lecam} hold,
\begin{equation}
\label{eq:lecam}
\begin{aligned}
\E_{+}d_{+}(\tauhat_{\bm{s}})+\E_{-}d_{-}(\tauhat_{\bm{s}})\ &\ge\ \int\bigl(d_{+}+d_{-}\bigr)\,d\min\bigl\{(P^{+})^n,(P^{-})^n\bigr\}\\
&\ge\ \frac{\zeta}{2}\Bigl(1-\TV\bigl((P^{+})^n,(P^{-})^n\bigr)\Bigr)\ \ge\ \frac{\zeta}{4}.
\end{aligned}
\end{equation}
Hence, by \eqref{eq:lecam}, $\max_{\pm}\E_{\pm}d_{\pm}(\tauhat_{\bm{s}})\ge\zeta/8=\tfrac{1}{16}\sqrt{\alpha(1-\alpha)/(n\pi_{\bm{s}})}$. By \eqref{eq:cov}, $d_{\pm}(\tauhat_{\bm{s}})=|F_{\bm{s}}(\tauhat_{\bm{s}})-(1-\alpha)|$ under $P^{\pm}$.
\end{proof}

\section{Relation to prior results}
\label{sec:related}

\Cref{tab:comparison} summarises how the present results relate to the closest guarantees in the literature. Three distinctions recur.

\begin{table}[!htbp]
\centering
\caption{Guarantees most closely related to the present results.}
\label{tab:comparison}
\vspace{6pt}
\small
\setlength{\tabcolsep}{4pt}
\renewcommand{\arraystretch}{1.15}
\begin{tabular}{>{\raggedright}p{2.5cm}>{\raggedright}p{2.3cm}>{\raggedright}p{2.0cm}>{\raggedright\arraybackslash}p{4.0cm}}
\toprule
Result & Coverage target & Type & Key conditions / rate \\
\midrule
\citet[Prop.~3]{vovk2012conditional} & each category (mask) & averaged over $\cD$ & exchangeability \\
\citet[Prop.~2a]{vovk2012conditional} & marginal & training-conditional & slack $\sqrt{\log(1/\delta)/(2n)}$ \\
\citet[Prop.~3]{ding2023class} & each class & averaged over $\cD$ & within-cluster two-sided KS $\le\epsilon$; sample split \\
\citet[Thm.~5.3]{zaffran2023conformal} & each mask & averaged over $\cD$ & MCAR, $Y\perp\!\!\!\perp M\mid X$, quantile domination; re-masking \\
\citet[Cor.~1]{gibbs2025conformal} & each group in finite $\mathcal{H}$ & averaged over $\cD$ & upper slack $|\mathcal{H}|/((n+1)P(G))$ \\
\citet[Cor.~3.3]{bairaktari2025kandinsky} & each group in finite $\mathcal{H}$ & training-conditional & $\pi_G^{-1}\bigl(\sqrt{|\mathcal{H}|/n}+\sqrt{\log(|\mathcal{H}|/\delta)/n}\bigr)$ \\
\citet[Thm.~1]{areces2024two} & weighted, VC dim.\ $d$ & minimax lower bound & $\sqrt{d\alpha(1-\alpha)/n}$ \\
\citet[Thm.~3.7]{fan2026beyond} & each mask (approx.) & training-conditional & $u^{-1/8}$ after tuning ($u$: calibration size $+1$) $+$ representation error \\
\midrule
\Cref{thm:validity} (this work) & each mask, nominal level & training-conditional & quantile dominance at level $1-\alpha$; any mechanism; no splitting \\
\Cref{thm:oracle} (this work) & each mask, upper & training-conditional & $\min_A\{2\varepsilon_A+\Delta^-_A(\bm{s})\}$; continuous $F_{\bm{s}'}$ \\
\Cref{thm:lower} (this work) & each mask & minimax lower bound & $\tfrac1{16}\sqrt{\alpha(1-\alpha)/(n\pi_{\bm{s}})}$ over $\cP^{\mathrm c}_{\down}$ \\
\bottomrule
\end{tabular}
\end{table}

\emph{Direction and structure of pooling.} \citet[Proposition~3]{ding2023class} bound the loss from pooling by a two-sided, pairwise Kolmogorov--Smirnov distance within clusters learned on a separate split. \Cref{thm:validity} requires only the one-sided discrepancy \eqref{eq:disclocal}, which compares distributions between the relevant quantiles and vanishes under quantile dominance, and the pooling sets are indexed by mask inclusion and selected without splitting.

\emph{Mechanism and masking.} \citet[Theorem~5.3]{zaffran2023conformal} establish mask-conditional validity of nested augmentation under MCAR missingness, $Y\perp\!\!\!\perp M\mid X$, and a domination assumption on conditional quantiles, with calibration points re-masked to the test pattern; the generalisation CP-MDA-Nested$^{\star}$ is mask-conditionally valid at level $1-2\alpha$ under the same conditions \citep[Theorem~4.3]{zaffran2024predictive}. Calibrating on artificially masked data incurs a coverage loss bounded by the discrepancy between the masked calibration distribution and the test distribution under the given mask \citep[Proposition~1]{fan2026mask}, and weighting by the corresponding likelihood ratio \citep[Theorem~1]{fan2026mask} or, when the ratio is bounded, acceptance--rejection sampling with it \citep[Theorem~2]{fan2026mask} removes this loss. Our procedure uses the observed masks only, needs neither re-masking nor likelihood ratios, and makes no assumption on the missingness mechanism.

\emph{Training-conditional guarantees and rates.} Mask-wise calibration and the observed-mask guarantee of \citet[Proposition~3.5]{fan2026beyond} hold on average over calibration draws. The all-mask guarantee of \citet[Theorem~3.7]{fan2026beyond} is approximate. For a fixed regularisation level $\lambda\le1$ it has an estimation term of order $\lambda^{-1/2}u^{-1/4}$, a regularisation bias of order $\lambda^{1/2}$ and a representation error $\Delta_{K,m}$, where in their notation $u=|I_2|+1$ is the calibration size plus one \citep[Section~3.3]{fan2026beyond}; tuning $\lambda$ gives the rate $u^{-1/8}$ \citep[Appendix~D.1]{fan2026beyond}. Group-conditional coverage over overlapping groups, for example the upward-closed families $\{\bm{s}:\bm{s}\succeq\bm{s}_0\}$, is available from \citet[Corollary~1]{gibbs2025conformal} and, in training-conditional form, from \citet[Corollary~3.3]{bairaktari2025kandinsky}. Those guarantees concern the groups in the chosen family rather than individual masks, and recovering every individual mask requires the $2^M-1$ mask indicators, in which case the bound of \citet[Corollary~3.3]{bairaktari2025kandinsky} carries the factor $\sqrt{|\mathcal{H}|/n}$ with $|\mathcal{H}|=2^M-1$. That bound involves an unspecified absolute constant, so it does not translate into a computable inflation of the level; \citet[Corollary~2.2]{duchi2025few} gives explicit constants for quantile regression over a partition into groups, at the price of a $\log(n/d)$ factor.

\section{Empirical study}
\label{sec:experiments}

This section evaluates the results of \cref{sec:results} empirically. \Cref{sec:synthetic} uses synthetic score distributions with known laws, so that coverage is computed exactly and each regime can be matched to the prediction of a specific result. \Cref{sec:realdominance} checks the dominance conditions of \cref{sec:dominanceclass} on the scores of a trained multimodal classifier on three public benchmarks, and \cref{sec:realcoverage} compares the per-mask coverage of nested pooling and mask-wise calibration on the same scores. \Cref{sec:setsize} reports the corresponding prediction-set sizes, and \cref{sec:baselines} compares nested pooling with existing methods for group-conditional and mask-conditional calibration.

\subsection{Synthetic experiments}
\label{sec:synthetic}

The synthetic study uses score distributions that are known in closed form, so the coverage $F_{\bm{s}}(\tauhat_{\bm{s}})$ in \eqref{eq:cov} of every threshold is computed exactly rather than estimated on test points. In regimes R1--R3 the score given the mask is Gaussian,
\begin{equation}
\label{eq:synthmodel}
R\mid\{\bm{S}=\bm{s}\}\ \sim\ \mathcal{N}\bigl(\beta\,(M-|\bm{s}|)+\theta\,s_1,\ 1\bigr),
\end{equation}
so that removing a modality raises the mean by $\beta$, while modality $1$ raises it by $\theta$. Regime R1 ($\beta=0.05$, $\theta=0$) and regime R2 ($\beta=0.5$, $\theta=0$) lie in $\cP_{\down}$, with small and large pooling bias $\Delta^{-}_{A}(\bm{s})$ in \eqref{eq:disc}. Regime R3 ($\beta=0.1$, $\theta=0.4$) mimics the UR-FUNNY pattern of \cref{sec:realdominance}: removing modality $1$ lowers the scores, so \eqref{eq:qdominance} fails for every pair that drops it together with at most two other modalities, in particular for every pair that drops modality $1$ alone. Regime R4 tests an informative missingness mechanism. A label $Y\in\{0,1\}$ with $P(Y=1)=1/2$ is drawn first, modality $m$ is then present independently with a probability $p_m(Y)$ that is lower when $Y=1$, and
\begin{equation}
\label{eq:synthlabel}
R\mid\{Y=y,\bm{S}=\bm{s}\}\ \sim\ \mathcal{N}\bigl(\beta\,(M-|\bm{s}|)+\kappa\,y,\ 1\bigr),\qquad \beta=0.1,
\end{equation}
so that $F_{\bm{s}}$ is the mixture of the two laws in \eqref{eq:synthlabel} with weights $P(Y=y\mid\bm{S}=\bm{s})$. Masks with fewer modalities carry more examples with $Y=1$. In R4a ($\kappa=1.5$) these examples are harder and nested stochastic dominance holds; in R4b ($\kappa=-1.5$) they are easier, and the mechanism alone breaks \eqref{eq:qdominance}.

Masks are drawn either uniformly on $\Smask$ or, in the skewed case, with modality $m$ present independently with probability decreasing linearly from $0.9$ to $0.3$ in $m$, conditionally on $\bm{S}\neq\bm{0}$. In R4 the presence probabilities decrease linearly in $m$ from $0.9$ to $0.5$ when $Y=0$ and from $0.6$ to $0.2$ when $Y=1$ (moderate label dependence), or from $0.95$ to $0.4$ and from $0.7$ to $0.1$ (strong label dependence). We use $n=5000$, $M\in\{3,6,10\}$, $\alpha=\delta=0.1$ and $500$ independent calibration samples per setting, and compare nested pooling \eqref{eq:lpc} with the depth chain \eqref{eq:chain}, mask-wise calibration at the inflated level $\gamma_{\{\bm{s}\}}$, Mondrian calibration at level $\lceil(1-\alpha)(n_{\bm{s}}+1)\rceil/n_{\bm{s}}$, and a single split-conformal threshold computed from all $n$ scores. The exact discrepancies $\Delta^{+}_{A,\alpha}(\bm{s})$ and $\Delta^{-}_A(\bm{s})$ are evaluated on a grid of mesh $0.002$.

\Cref{tab:synthetic} reports the results. Under nested dominance (R1, R2, R4a) and under the violation of R3, nested pooling never produced a coverage below $1-\alpha$ for any mask in any of the $500$ calibration samples, at every $M$ and for both mask laws, with smallest $10$th percentile $0.914$. Mondrian calibration, which is valid only on average over calibration draws, had at least one mask below $1-\alpha$ in at least $98\%$ of the samples, and the single split-conformal threshold did so in at least $93\%$. Mask-wise calibration at the inflated level was valid but trivial: with uniform masks and $M\ge6$, every threshold was infinite.

\begin{table}[!htbp]
\centering
\caption{Synthetic experiments, $n=5000$, $\alpha=\delta=0.1$, $500$ calibration samples per row. $\bar n_{\bm{s}}$: average calibration points per mask. Max $\Delta^{+}$: largest $\Delta^{+}_{A,\alpha}(\bm{s})$ in \eqref{eq:disclocal} over masks and candidates. Fail: percentage of calibration samples in which at least one mask has coverage below $1-\alpha$; for nested pooling also below the bound in \eqref{eq:validity} (column Thm~1). Trivial: percentage of mask thresholds equal to $+\infty$. Min $q_{0.1}$: smallest, over masks, $10$th percentile of coverage. Over: over-coverage averaged over masks. $n_{\widehat{A}}/n_{\bm{s}}$: median ratio of the selected pooled sample size to the mask's own, over finite thresholds.}
\label{tab:synthetic}
\vspace{6pt}
\footnotesize
\setlength{\tabcolsep}{2.6pt}
\begin{tabular}{lrrrrrrrrrrr}
\toprule
 & & & & Mondrian & Mask-wise & \multicolumn{6}{c}{Nested pooling} \\
\cmidrule(lr){5-5}\cmidrule(lr){6-6}\cmidrule(lr){7-12}
Regime & $M$ & $\bar n_{\bm{s}}$ & Max $\Delta^{+}$ & Fail & Trivial & Fail & Thm~1 & Min $q_{0.1}$ & Over & Trivial & $n_{\widehat{A}}/n_{\bm{s}}$ \\
\midrule
\multicolumn{12}{l}{\emph{Uniform masks (R1--R3), moderate label dependence (R4)}}\\
R1 & 3 & 714 & 0.000 & 99 & 0 & 0 & 0 & 0.926 & 0.045 & 0 & 2.9 \\
 & 6 & 79 & 0.000 & 100 & 100 & 0 & 0 & 0.941 & 0.081 & 33 & 12.6 \\
 & 10 & 5 & 0.000 & 100 & 100 & 0 & 0 & 0.956 & 0.098 & 83 & 159.5 \\
\addlinespace
R2 & 3 & 714 & 0.000 & 99 & 0 & 0 & 0 & 0.946 & 0.057 & 0 & 1.0 \\
 & 6 & 79 & 0.000 & 100 & 100 & 0 & 0 & 0.991 & 0.098 & 33 & 9.0 \\
 & 10 & 5 & 0.000 & 100 & 100 & 0 & 0 & 1.000 & 0.100 & 83 & 147.2 \\
\addlinespace
R3 & 3 & 714 & 0.063 & 98 & 0 & 0 & 0 & 0.914 & 0.041 & 0 & 2.9 \\
 & 6 & 79 & 0.063 & 100 & 100 & 0 & 0 & 0.939 & 0.080 & 33 & 12.6 \\
 & 10 & 5 & 0.063 & 100 & 100 & 0 & 0 & 0.962 & 0.098 & 83 & 159.5 \\
\addlinespace
R4a & 3 & 714 & 0.000 & 98 & 29 & 0 & 0 & 0.932 & 0.062 & 14 & 1.0 \\
 & 6 & 79 & 0.000 & 100 & 100 & 0 & 0 & 0.971 & 0.094 & 41 & 9.9 \\
 & 10 & 5 & 0.000 & 100 & 100 & 0 & 0 & 0.982 & 0.100 & 87 & 75.7 \\
\addlinespace
R4b & 3 & 714 & 0.165 & 98 & 29 & 97 & 0 & 0.883 & 0.034 & 14 & 2.8 \\
 & 6 & 79 & 0.266 & 100 & 100 & 100 & 0 & 0.870 & 0.057 & 41 & 12.5 \\
 & 10 & 5 & 0.271 & 100 & 100 & 90 & 0 & 0.880 & 0.093 & 87 & 81.3 \\
\midrule
\multicolumn{12}{l}{\emph{Skewed masks (R1--R3), strong label dependence (R4)}}\\
R1 & 3 & 714 & 0.000 & 98 & 42 & 0 & 0 & 0.924 & 0.060 & 28 & 3.4 \\
 & 6 & 79 & 0.000 & 100 & 96 & 0 & 0 & 0.937 & 0.089 & 66 & 8.4 \\
 & 10 & 5 & 0.000 & 100 & 100 & 0 & 0 & 0.951 & 0.099 & 95 & 55.6 \\
\addlinespace
R2 & 3 & 714 & 0.000 & 98 & 42 & 0 & 0 & 0.926 & 0.070 & 28 & 1.0 \\
 & 6 & 79 & 0.000 & 100 & 96 & 0 & 0 & 0.974 & 0.097 & 66 & 5.1 \\
 & 10 & 5 & 0.000 & 100 & 100 & 0 & 0 & 0.996 & 0.100 & 95 & 39.0 \\
\addlinespace
R3 & 3 & 714 & 0.063 & 98 & 42 & 0 & 0 & 0.924 & 0.062 & 28 & 3.4 \\
 & 6 & 79 & 0.063 & 100 & 96 & 0 & 0 & 0.944 & 0.090 & 66 & 8.3 \\
 & 10 & 5 & 0.063 & 100 & 100 & 0 & 0 & 0.964 & 0.099 & 95 & 54.6 \\
\addlinespace
R4a & 3 & 714 & 0.000 & 99 & 29 & 0 & 0 & 0.930 & 0.066 & 14 & 1.0 \\
 & 6 & 79 & 0.000 & 100 & 98 & 0 & 0 & 0.967 & 0.094 & 47 & 10.8 \\
 & 10 & 5 & 0.000 & 100 & 100 & 0 & 0 & 0.984 & 0.100 & 87 & 75.6 \\
\addlinespace
R4b & 3 & 714 & 0.218 & 98 & 29 & 99 & 0 & 0.878 & 0.034 & 14 & 3.3 \\
 & 6 & 79 & 0.282 & 100 & 98 & 100 & 0 & 0.866 & 0.059 & 47 & 14.2 \\
 & 10 & 5 & 0.289 & 100 & 100 & 97 & 0 & 0.872 & 0.092 & 87 & 86.5 \\
\bottomrule
\end{tabular}
\end{table}

\begin{figure}[!htbp]
\centering
\includegraphics[width=\textwidth]{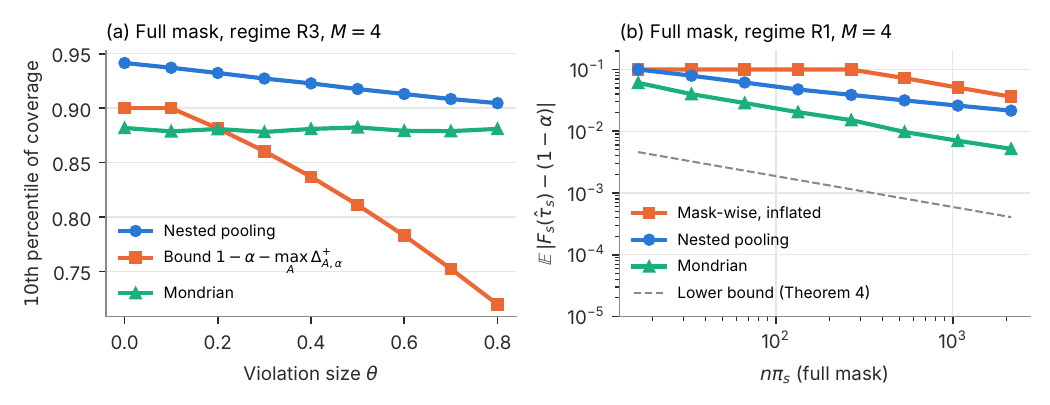}
\caption{Synthetic experiments for the full mask with $M=4$, uniform masks and $500$ calibration samples per point. (a) Regime R3 with $\beta=0.1$ and violation size $\theta$ in \eqref{eq:synthmodel}: $10$th percentile of coverage and the lower bound of \eqref{eq:validity}. The dashed line marks $1-\alpha$. (b) Regime R1, $n$ from $250$ to $32000$: mean absolute coverage error against $n\pi_{\bm{s}}$, with the lower bound \eqref{eq:lower} of \cref{thm:lower} (dashed).}
\label{fig:synthetic}
\end{figure}

R4b shows that the mechanism matters only through the laws $F_{\bm{s}}$. With the same kind of label-dependent missingness as R4a but easier examples in the masks with fewer modalities, quantile dominance fails with $\max\Delta^{+}_{A,\alpha}(\bm{s})$ between $0.165$ and $0.289$, and nested pooling falls below $1-\alpha$ in $90$--$100\%$ of the samples, with smallest $10$th percentile between $0.866$ and $0.883$. The lower bound of \eqref{eq:validity} was nevertheless never violated, in this or any other regime, in agreement with \cref{thm:validity}. In R3 the violation is smaller ($\max\Delta^{+}_{A,\alpha}=0.063$) and did not reduce coverage below $1-\alpha$. \Cref{fig:synthetic}(a) shows the same effect as $\theta$ grows: the bound of \eqref{eq:validity} for the full mask decreases from $0.90$ to $0.72$, while the $10$th percentile of its coverage decreases only from $0.941$ to $0.905$, because the violating masks form only part of the pool and the inflated level $\gamma_A$ moves the pooled quantile into the upper tail, as observed on UR-FUNNY in \cref{sec:realcoverage}.

The upper bound \eqref{eq:oracle} was never violated either. The selected pooling sets follow the bias--variance trade-off in \cref{thm:oracle}. With $M=3$ and uniform masks, the median ratio $n_{\widehat{A}}/n_{\bm{s}}$ is $2.9$ in R1, where pooling bias is small, and $1.0$ in R2, where pooling one level down already costs $\Delta^{-}_{A}(\bm{s})\approx0.20$, so the procedure returns the mask-wise threshold and matches its over-coverage of $0.057$. In R1 the average over-coverage falls to $0.045$. For larger $M$ the union bound in \eqref{eq:slack} sets the limit: a candidate has a finite threshold only if $\gamma_A\le1$, that is $n_A\ge\log(K/\delta)/(2\alpha^{2})$, which is about $540$ points for $M=10$, where $K=M2^{M-1}=5120$. With about five points per mask, only masks whose down-set holds that many points receive finite thresholds, and $83$--$95\%$ of thresholds remain infinite, against $100\%$ for mask-wise calibration.

\Cref{fig:synthetic}(b) shows the corresponding rates for the full mask in R1. The mask-wise threshold is infinite until $n\pi_{\bm{s}}\approx270$, and its error then decreases at the rate $(n\pi_{\bm{s}})^{-1/2}$. Nested pooling is below it throughout, with error $0.022$ against $0.036$ at $n\pi_{\bm{s}}\approx2100$, and its decrease flattens as $n$ grows, which is consistent with the bias term $\Delta^{-}_A(\bm{s})$ in \eqref{eq:oracle} limiting how far it can pool. Mondrian calibration has the smallest absolute error because it targets $1-\alpha$ without inflation, but, as \cref{tab:synthetic} shows, it does not satisfy \eqref{eq:maskvalid}. All three errors lie above the lower bound \eqref{eq:lower}.

\subsection{Real-data check of nested dominance}
\label{sec:realdominance}

We use the evidential multimodal classifier of \citet{moayedikia2026conformal} on three public benchmarks: AV-MNIST (image and audio, $M=2$, 10 classes) and CMU-MOSEI (text, audio and visual, $M=3$, 7 classes) from MultiBench \citep{liang2021multibench}, and UR-FUNNY (text, audio and visual, $M=3$, 2 classes) \citep{hasan2019urfunny,liang2021multibench}. One model is trained per dataset with the training configuration of \citet{moayedikia2026conformal}. Every example of the calibration split ($n=5000$, $1995$ and $1799$, respectively) is then scored under every mask $\bm{s}\in\Smask$ by removing the absent modalities at inference, which yields paired samples from all score distributions $F_{\bm{s}}$. The conformity score is
\begin{equation}
\label{eq:mccfscore}
r_{\lambda}(x,y,\bm{s}) := 1-\hat{p}_{y}(x,\bm{s})+\lambda\,u(x,\bm{s}),
\end{equation}
where $\hat{p}_{y}$ is the predicted probability of the true label and $u=K_{\mathrm{c}}/S\in(0,1]$ is the vacuity of the Dirichlet output, with $K_{\mathrm{c}}$ classes and Dirichlet strength $S$ \citep[Equation~(1)]{sensoy2018evidential}, as in \citet{moayedikia2026conformal}. The modality-specific Dirichlet opinions are fused by a Dempster--Shafer rule as in trusted multi-view classification \citep{han2021trusted,han2023trusted}, and evidential quantities of this kind have also been used to build conformity scores \citep[Section~3]{karimi2024evidential}. We evaluate \eqref{eq:mccfscore} with $\lambda=0.5$, the value used in training, and with $\lambda=0$, which removes the vacuity term while keeping the same model. With $\lambda=0$ the sets \eqref{eq:set} threshold the predicted probability of each label within each mask, as in the plug-in least-ambiguous classifiers of \citet[Section~4.1]{sadinle2019least}, which minimise the expected set size under marginal coverage when the predicted probabilities are correct \citep[Theorem~1]{sadinle2019least}. Throughout, $\alpha=\delta=0.1$.

For each pair $\bm{s}'\prec\bm{s}$ we record whether the empirical quantiles violate \eqref{eq:qdominance}, that is whether $\hat q_{\bm{s}'}<\hat q_{\bm{s}}$, together with the excess $\hat q_{\bm{s}}-\hat q_{\bm{s}'}$. We also estimate the discrepancy $\Delta^{+}_{\{\bm{s}'\}}(\bm{s})$ of \eqref{eq:disc} from the empirical distribution functions, globally and restricted to scores between the empirical quantiles of $F_{\bm{s}}$ at levels $1-\alpha\pm0.05$. Each estimate is compared with the $95$th percentile of its distribution under $200$ paired permutations, which swap the two scores of an example at random and so mimic equality of $F_{\bm{s}'}$ and $F_{\bm{s}}$.

\begin{figure}[!htbp]
\centering
\includegraphics[width=\textwidth]{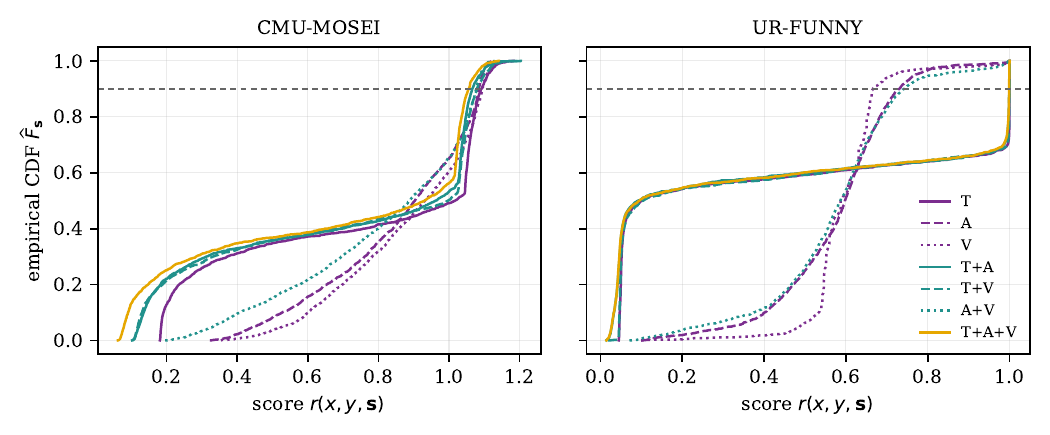}
\caption{Empirical distribution functions of the score \eqref{eq:mccfscore} with $\lambda=0.5$ under every mask (T: text, A: audio, V: visual), on the calibration split. The dashed line marks the level $1-\alpha=0.9$. Left: CMU-MOSEI, where masks with fewer modalities reach the level at larger scores. Right: UR-FUNNY, where masks containing text reach the level at larger scores than masks without it.}
\label{fig:cdfs}
\end{figure}

\Cref{tab:dominance} shows that the weaker condition \eqref{eq:qdominance} can hold where \eqref{eq:dominance} fails. On CMU-MOSEI with $\lambda=0.5$, the permutation test detects a violation of stochastic dominance for five pairs over the whole score range, yet for none near the $0.9$ quantile and the quantile order holds for all twelve pairs (\cref{fig:cdfs}, left), the situation of \cref{fig:dominance}b. AV-MNIST with $\lambda=0.5$ satisfies both. Removing the vacuity term reverses the picture: with $\lambda=0$ the quantile order fails for one of two pairs on AV-MNIST and for all twelve pairs on CMU-MOSEI. The vacuity term is what orders the scores. On every dataset, the average vacuity of the model decreases whenever a modality is added, for all pairs $\bm{s}'\prec\bm{s}$, so the term $\lambda u$ raises the scores of masks with fewer modalities relative to those of their supermasks. This is consistent with the property of Dempster--Shafer combination that fusing an additional opinion never increases the uncertainty mass \citep[Proposition~3.3]{han2023trusted}.

\begin{table}[!htbp]
\centering
\caption{Checks of nested dominance on the calibration split. Pairs: all $\bm{s}'\prec\bm{s}$. Quantile order: pairs violating \eqref{eq:qdominance} at $1-\alpha=0.9$, with the largest excess $\hat q_{\bm{s}}-\hat q_{\bm{s}'}$ (--- if none). Permutation test: pairs whose estimated $\Delta^{+}$ exceeds the $95$th permutation percentile, over all scores (global) and near the $0.9$ quantile (local).}
\label{tab:dominance}
\vspace{6pt}
\small
\setlength{\tabcolsep}{5pt}
\begin{tabular}{llccccc}
\toprule
 & & & \multicolumn{2}{c}{Quantile order} & \multicolumn{2}{c}{Permutation test} \\
\cmidrule(lr){4-5}\cmidrule(lr){6-7}
Dataset & $\lambda$ & Pairs & Violations & Max excess & Global & Local \\
\midrule
AV-MNIST  & 0.5 & 2  & 0  & ---   & 0  & 0  \\
          & 0   & 2  & 1  & 0.011 & 2  & 2  \\
CMU-MOSEI & 0.5 & 12 & 0  & ---   & 5  & 0  \\
          & 0   & 12 & 12 & 0.053 & 12 & 12 \\
UR-FUNNY  & 0.5 & 12 & 7  & 0.333 & 6  & 7  \\
          & 0   & 12 & 12 & 0.410 & 10 & 12 \\
\bottomrule
\end{tabular}
\end{table}

UR-FUNNY violates the quantile order even with $\lambda=0.5$, and the seven violating pairs are exactly those in which text is absent from $\bm{s}'$ and present in $\bm{s}$. With text present, the model is confident on most examples, whether correct or not, so the scores concentrate near $0$ and near $1$, and the $0.9$ quantile lies near $1$ ($\hat q\approx0.98$ for every mask with text). Without text, predictions are uncertain and the scores concentrate around $0.6$, giving $\hat q$ between $0.57$ and $0.65$ (\cref{fig:cdfs}, right). Adding a modality therefore lowers vacuity on this dataset too, but it raises the upper tail of $1-\hat p_{y}$ by more, because the confident errors it produces have scores near $1$. This is a failure of \cref{def:qdominance} that a vacuity term of the form \eqref{eq:mccfscore} cannot repair.

\subsection{Coverage of nested pooling and mask-wise calibration}
\label{sec:realcoverage}

For each dataset and $\lambda$ we draw $200$ random half-splits of the scored examples. In the calibration half, each example is assigned one mask uniformly at random and keeps only its score under that mask, so that every mask receives about $n/(2|\Smask|)$ calibration points: about $833$ on AV-MNIST, $142$ on CMU-MOSEI and $128$ on UR-FUNNY. The masks are therefore missing completely at random in this experiment, which is a special case of the mechanisms covered by \cref{thm:validity}. In the test half, coverage under mask $\bm{s}$ is the fraction of test examples whose score under $\bm{s}$ is at most the threshold for $\bm{s}$. We compare three thresholds per mask: mask-wise (Mondrian) split conformal calibration \citep{vovk2012conditional}, whose guarantee holds on average over calibration draws; mask-wise calibration at the inflated level $1-\alpha+\sqrt{\log(K/\delta)/(2n_{\bm{s}})}$, the singleton candidate of \eqref{eq:lpc}, which is training-conditional; and nested pooling \eqref{eq:lpc} with the depth-chain family \eqref{eq:chain}. Training-conditional validity at $(\alpha,\delta)=(0.1,0.1)$ requires the $10$th percentile of the coverage over splits to be at least $0.9$ for every mask.

\Cref{tab:coverage} reports the results. Mondrian calibration has mean coverage between $0.900$ and $0.907$ for every mask, as its averaged guarantee predicts, but its $10$th percentile falls below $0.9$ for every mask, so it is not training-conditionally valid at $\delta=0.1$. Mask-wise calibration at the inflated level is valid, but with about $140$ points per mask, as on CMU-MOSEI and UR-FUNNY, the inflated level exceeds $1$, the threshold is infinite and coverage is $1$ on every mask. Nested pooling is valid on all three datasets when $\lambda=0.5$, with minimum $10$th percentiles of $0.934$, $0.969$ and $0.950$, and it reduces the masks with coverage $1$ to the three single-modality masks on CMU-MOSEI and to four masks on UR-FUNNY. Single-modality masks have no proper submask to pool with, so the depth-chain family leaves them with the mask-wise threshold.

\begin{table}[!htbp]
\centering
\caption{Coverage over $200$ calibration/test splits with $\alpha=\delta=0.1$. $n_{\bm{s}}$: average calibration points per mask. Min $q_{0.1}$: smallest, over masks, $10$th percentile of coverage across splits. Coverage $1$: masks whose mean coverage equals $1$, out of $|\Smask|$.}
\label{tab:coverage}
\vspace{6pt}
\small
\setlength{\tabcolsep}{5pt}
\begin{tabular}{llccccc}
\toprule
 & & & Mondrian & Mask-wise, inflated & \multicolumn{2}{c}{Nested pooling} \\
\cmidrule(lr){4-4}\cmidrule(lr){5-5}\cmidrule(lr){6-7}
Dataset & $\lambda$ & $n_{\bm{s}}$ & Min $q_{0.1}$ & Coverage $1$ & Min $q_{0.1}$ & Coverage $1$ \\
\midrule
AV-MNIST  & 0.5 & 833 & 0.885 & 0/3 & 0.934 & 0/3 \\
          & 0   & 833 & 0.885 & 0/3 & 0.903 & 0/3 \\
CMU-MOSEI & 0.5 & 142 & 0.866 & 7/7 & 0.969 & 3/7 \\
          & 0   & 142 & 0.863 & 7/7 & 0.837 & 3/7 \\
UR-FUNNY  & 0.5 & 128 & 0.861 & 7/7 & 0.950 & 4/7 \\
          & 0   & 128 & 0.863 & 7/7 & 0.852 & 3/7 \\
\bottomrule
\end{tabular}
\end{table}

With $\lambda=0$, the quantile order fails (\cref{tab:dominance}) and nested pooling under-covers: the minimum $10$th percentile is $0.903$ on AV-MNIST, $0.837$ on CMU-MOSEI and $0.852$ on UR-FUNNY, in each case for the full mask, which pools the most. This is the loss that the robustness term in \eqref{eq:validity} allows. On UR-FUNNY with $\lambda=0.5$, the quantile order also fails, yet coverage is maintained. The pooled threshold is the $\gamma_A$-quantile of a mixture in which the violating masks are only part of the pool, and the inflated level $\gamma_A$ moves that quantile further into the upper tail, so the violations in \cref{tab:dominance} did not translate into a coverage loss in this experiment.

\subsection{Prediction-set size}
\label{sec:setsize}

Prediction-set sizes are computed on the same $200$ splits as in \cref{sec:realcoverage}, so the coverage of every threshold is the one reported in \cref{tab:coverage}. For each test example and mask $\bm{s}$, the set \eqref{eq:set} contains the labels whose score \eqref{eq:mccfscore} under $\bm{s}$ is at most the threshold for $\bm{s}$, and we record its size and whether it contains all labels. Masks with a single modality have no proper submask, so nested pooling returns the mask-wise threshold for them, and \cref{tab:setsize} reports averages over the masks with at least two modalities: one on AV-MNIST and four on CMU-MOSEI and UR-FUNNY.

\begin{table}[!htbp]
\centering
\caption{Prediction-set size over the $200$ calibration/test splits of \cref{tab:coverage}, averaged over masks with at least two modalities. $K_{\mathrm{c}}$: number of classes. Size: mean number of labels in the set. Full: percentage of sets that contain all $K_{\mathrm{c}}$ labels.}
\label{tab:setsize}
\vspace{6pt}
\small
\setlength{\tabcolsep}{5pt}
\begin{tabular}{llccccccc}
\toprule
 & & & \multicolumn{2}{c}{Mondrian} & \multicolumn{2}{c}{Mask-wise, inflated} & \multicolumn{2}{c}{Nested pooling} \\
\cmidrule(lr){4-5}\cmidrule(lr){6-7}\cmidrule(lr){8-9}
Dataset & $\lambda$ & $K_{\mathrm{c}}$ & Size & Full & Size & Full & Size & Full \\
\midrule
AV-MNIST  & 0.5 & 10 & 4.64 & 32.5 & 6.84 & 56.6 & 6.84 & 56.6 \\
          & 0   & 10 & 1.80 & 0.1  & 2.99 & 10.8 & 1.89 & 0.1  \\
CMU-MOSEI & 0.5 & 7  & 4.95 & 49.4 & 7.00 & 100.0 & 6.46 & 82.9 \\
          & 0   & 7  & 5.10 & 57.8 & 7.00 & 100.0 & 5.39 & 65.9 \\
UR-FUNNY  & 0.5 & 2  & 1.71 & 71.0 & 2.00 & 100.0 & 1.94 & 93.8 \\
          & 0   & 2  & 1.71 & 71.1 & 2.00 & 100.0 & 1.79 & 79.2 \\
\bottomrule
\end{tabular}
\end{table}

Among the two training-conditionally valid procedures, nested pooling never gives larger sets than mask-wise calibration at the inflated level, as the construction \eqref{eq:lpc} guarantees, and it gives smaller sets wherever the inflated mask-wise threshold is infinite. On CMU-MOSEI with $\lambda=0.5$, the mean set size on masks with at least two modalities falls from $7.00$ to $6.46$ and the share of sets containing all seven labels from $100\%$ to $82.9\%$. On UR-FUNNY with $\lambda=0.5$ the size falls from $2.00$ to $1.94$, with $93.8\%$ of sets still containing both labels. On AV-MNIST with $\lambda=0.5$, the two procedures coincide on the full mask in every split: the audio-only scores are much larger than the image-only scores, so pooling one level down carries a large bias $\Delta^{-}_{A}(\bm{s})$ and the selection returns the mask-wise threshold, as \cref{thm:oracle} anticipates. On AV-MNIST with $\lambda=0$, where nested pooling remains valid (\cref{tab:coverage}), the selection pools the full mask with both single-modality masks and reduces the mean set size from $2.99$ to $1.89$ and the share of full sets from $10.8\%$ to $0.1\%$. On CMU-MOSEI and UR-FUNNY the gains are modest. With about $140$ calibration points per mask, the inflated level $\gamma_A$ in \eqref{eq:slack} remains about $0.95$ even for the largest pool, which contains all seven masks and about $1000$ points on CMU-MOSEI and $900$ on UR-FUNNY.

Mondrian calibration gives the smallest sets on every dataset, for example $4.95$ on CMU-MOSEI with $\lambda=0.5$, but it attains $1-\alpha$ only on average over calibration draws (\cref{tab:coverage}), so its sets are not comparable with those of the two training-conditionally valid procedures. The same caution applies to the nested-pooling sets on CMU-MOSEI and UR-FUNNY at $\lambda=0$ ($5.39$ and $1.79$), which come with the under-coverage of the full mask reported in \cref{tab:coverage}. Comparing the two values of $\lambda$ for Mondrian calibration isolates the effect of the vacuity term on set size. On AV-MNIST the term more than doubles the mean set size on the full mask, from $1.80$ to $4.64$, whereas on the masks with at least two modalities of CMU-MOSEI ($5.10$ and $4.95$) and UR-FUNNY ($1.71$ in both cases) it leaves the size essentially unchanged. The term that makes quantile dominance hold (\cref{sec:realdominance}) thus has a cost in set size that depends on the dataset.

\subsection{Comparison with baselines}
\label{sec:baselines}

We compare nested pooling with the closest existing procedures, each implemented as described by its authors with the modality mask as the only covariate. Split conformal prediction and Mondrian calibration are as in \cref{sec:realcoverage}. Conditional calibration \citep[Section~2.2 and Algorithm~1]{gibbs2025conformal} and Kandinsky conformal prediction \citep[Algorithms~1--2]{bairaktari2025kandinsky} use the first-order group family consisting of all masks and, for each modality, the masks that contain it; this is also the configuration of the coordinate-wise guarantee of \citet[Theorem~3.4]{fan2026beyond} without its tree embedding, which requires the raw inputs. Clustered conformal prediction \citep[Sections~2.1--2.2]{ding2023class} treats masks as classes and uses the tuning rule of \citet[Section~3.1]{ding2023class}. CP-MDA-Exact \citep[Algorithm~1]{zaffran2023conformal} calibrates mask $\bm{s}$ on the calibration points whose mask contains $\bm{s}$, re-scored under $\bm{s}$, and CP-MDA-Nested$^{\star}$ \citep[Algorithm~1 and Section~4.1]{zaffran2024predictive} compares each calibration score with the test score under the intersection of the two masks. Both re-masking methods are applicable here only because every benchmark example was scored under every mask (\cref{sec:realdominance}). The guarantees differ: conditional calibration, clustered calibration and the two re-masking methods target coverage averaged over calibration draws, for groups, clusters and masks respectively, the latter two under missingness completely at random; Kandinsky conformal prediction targets training-conditional coverage of the groups, with an unspecified constant in its bound; nested pooling and inflated mask-wise calibration target training-conditional coverage of every mask.

\begin{table}[!htbp]
\centering
\caption{Comparison with existing methods on the $200$ calibration/test splits of \cref{tab:coverage}, with $\alpha=\delta=0.1$. Conditional calibration and Kandinsky use the groups of all masks and of masks containing each modality. Set sizes are averaged over masks with at least two modalities, as in \cref{tab:setsize}.}
\label{tab:baselines}
\vspace{6pt}
\small
\setlength{\tabcolsep}{5pt}
\begin{tabular}{lcccccc}
\toprule
 & \multicolumn{2}{c}{AV-MNIST} & \multicolumn{2}{c}{CMU-MOSEI} & \multicolumn{2}{c}{UR-FUNNY} \\
\cmidrule(lr){2-3}\cmidrule(lr){4-5}\cmidrule(lr){6-7}
Method & $\lambda=0.5$ & $\lambda=0$ & $\lambda=0.5$ & $\lambda=0$ & $\lambda=0.5$ & $\lambda=0$ \\
\midrule
\multicolumn{7}{l}{\emph{Smallest $10$th percentile of per-mask coverage}}\\
Split conformal & 0.728 & 0.863 & 0.822 & 0.786 & 0.722 & 0.793 \\
Mondrian & 0.885 & 0.885 & 0.866 & 0.863 & 0.861 & 0.863 \\
Mask-wise, inflated & 0.934 & 0.934 & 1.000 & 1.000 & 1.000 & 1.000 \\
Conditional calibration & 0.884 & 0.885 & 0.859 & 0.853 & 0.823 & 0.821 \\
Kandinsky & 0.883 & 0.884 & 0.856 & 0.851 & 0.817 & 0.817 \\
Clustered & 0.884 & 0.885 & 0.842 & 0.818 & 0.778 & 0.838 \\
CP-MDA-Exact & 0.885 & 0.885 & 0.872 & 0.863 & 0.861 & 0.868 \\
CP-MDA-Nested$^{\star}$ & 0.887 & 0.888 & 0.880 & 0.879 & 0.882 & 0.881 \\
Nested pooling & 0.934 & 0.903 & 0.969 & 0.837 & 0.950 & 0.852 \\
\midrule
\multicolumn{7}{l}{\emph{Smallest mean per-mask coverage}}\\
Split conformal & 0.747 & 0.881 & 0.839 & 0.807 & 0.739 & 0.822 \\
Mondrian & 0.900 & 0.900 & 0.901 & 0.901 & 0.903 & 0.903 \\
Mask-wise, inflated & 0.946 & 0.945 & 1.000 & 1.000 & 1.000 & 1.000 \\
Conditional calibration & 0.899 & 0.900 & 0.888 & 0.883 & 0.866 & 0.863 \\
Kandinsky & 0.899 & 0.899 & 0.886 & 0.881 & 0.866 & 0.860 \\
Clustered & 0.900 & 0.900 & 0.887 & 0.875 & 0.854 & 0.883 \\
CP-MDA-Exact & 0.899 & 0.900 & 0.901 & 0.899 & 0.901 & 0.901 \\
CP-MDA-Nested$^{\star}$ & 0.899 & 0.900 & 0.901 & 0.899 & 0.901 & 0.901 \\
Nested pooling & 0.946 & 0.909 & 0.979 & 0.857 & 0.968 & 0.869 \\
\midrule
\multicolumn{7}{l}{\emph{Mean set size, masks with at least two modalities}}\\
Split conformal & 8.95 & 1.83 & 5.37 & 4.89 & 1.66 & 1.60 \\
Mondrian & 4.64 & 1.80 & 4.95 & 5.10 & 1.71 & 1.71 \\
Mask-wise, inflated & 6.84 & 2.99 & 7.00 & 7.00 & 2.00 & 2.00 \\
Conditional calibration & 4.61 & 1.80 & 4.87 & 4.94 & 1.69 & 1.69 \\
Kandinsky & 4.59 & 1.79 & 4.84 & 4.91 & 1.69 & 1.69 \\
Clustered & 4.63 & 1.80 & 5.07 & 4.93 & 1.73 & 1.68 \\
CP-MDA-Exact & 4.64 & 1.80 & 4.92 & 5.06 & 1.71 & 1.71 \\
CP-MDA-Nested$^{\star}$ & 7.85 & 6.50 & 5.22 & 5.23 & 1.91 & 1.91 \\
Nested pooling & 6.84 & 1.89 & 6.46 & 5.39 & 1.94 & 1.79 \\
\bottomrule
\end{tabular}
\end{table}

\Cref{tab:baselines} reports the results. Only the two procedures designed for training-conditional validity of every mask keep the $10$th percentile of coverage at or above $0.9$ for every mask: inflated mask-wise calibration everywhere, at the price of trivial sets on CMU-MOSEI and UR-FUNNY, and nested pooling with $\lambda=0.5$ on all three datasets and with $\lambda=0$ on AV-MNIST. For every other method and setting the smallest $10$th percentile lies between $0.778$ and $0.888$, and for split conformal prediction it falls to $0.722$. Mondrian calibration and the two re-masking methods attain mean coverage of at least $0.899$ for every mask, which is the averaged guarantee they target; masks are assigned completely at random in this protocol, so the assumptions of \citet[Theorem~5.3]{zaffran2023conformal} and \citet[Theorem~4.3]{zaffran2024predictive} hold. Conditional calibration, Kandinsky and clustered calibration guarantee coverage for groups or clusters rather than masks, and their smallest mean per-mask coverage falls to $0.863$, $0.860$ and $0.854$ on UR-FUNNY. Their sets, like those of Mondrian calibration and CP-MDA-Exact, are smaller than those of nested pooling, for example $4.84$ to $5.07$ labels against $6.46$ on CMU-MOSEI with $\lambda=0.5$; the difference is the price of a guarantee that holds for the realised calibration sample and for every mask. CP-MDA-Nested$^{\star}$, whose guarantee is at level $1-2\alpha$, gives large sets on AV-MNIST ($7.85$ and $6.50$ labels).

Because the masks are assigned completely at random in \cref{tab:baselines}, the real-data comparison cannot show the effect of the missingness mechanism. \Cref{tab:baselines_synth} therefore repeats the comparison on the synthetic regimes of \cref{sec:synthetic} with $M=3$, $n=5000$, uniform masks for R1 and R3 and moderate label dependence for R4, over $100$ calibration samples. For CP-MDA-Exact, a calibration point is re-scored under a smaller mask by keeping its label and noise in \eqref{eq:synthmodel} and \eqref{eq:synthlabel}.

\begin{table}[!htbp]
\centering
\caption{Comparison with existing methods on the synthetic regimes of \cref{sec:synthetic} with $M=3$, $n=5000$ and $\alpha=\delta=0.1$, over $100$ calibration samples. Fail: percentage of calibration samples in which at least one mask has coverage below $1-\alpha$. Min mean: smallest mean per-mask coverage. Coverage is computed exactly.}
\label{tab:baselines_synth}
\vspace{6pt}
\footnotesize
\setlength{\tabcolsep}{3.5pt}
\begin{tabular}{lcccccccc}
\toprule
 & \multicolumn{2}{c}{R1} & \multicolumn{2}{c}{R3} & \multicolumn{2}{c}{R4a} & \multicolumn{2}{c}{R4b} \\
\cmidrule(lr){2-3}\cmidrule(lr){4-5}\cmidrule(lr){6-7}\cmidrule(lr){8-9}
Method & Fail & Min mean & Fail & Min mean & Fail & Min mean & Fail & Min mean \\
\midrule
Split conformal & 93 & 0.894 & 100 & 0.855 & 100 & 0.830 & 100 & 0.858 \\
Mondrian & 96 & 0.899 & 98 & 0.899 & 97 & 0.899 & 99 & 0.899 \\
Conditional calibration & 94 & 0.900 & 98 & 0.899 & 100 & 0.880 & 100 & 0.880 \\
Kandinsky & 94 & 0.899 & 98 & 0.898 & 100 & 0.879 & 100 & 0.879 \\
Clustered & 98 & 0.899 & 99 & 0.899 & 98 & 0.899 & 99 & 0.899 \\
CP-MDA-Exact & 84 & 0.900 & 74 & 0.900 & 100 & 0.782 & 41 & 0.901 \\
Nested pooling & 0 & 0.931 & 0 & 0.919 & 0 & 0.941 & 97 & 0.889 \\
\bottomrule
\end{tabular}
\end{table}

Nested pooling never fell below $1-\alpha$ in R1, R3 and R4a, while every other method did so in at least $74\%$ of the calibration samples. The label-dependent mechanism of R4a separates the methods most clearly. Masks with more modalities carry fewer of the harder examples with $Y=1$, so re-scoring them under a smaller mask produces scores that are stochastically smaller than those of the examples genuinely observed under that mask, and CP-MDA-Exact under-covers with smallest mean per-mask coverage $0.782$. Conditional calibration and Kandinsky lose their per-mask coverage in R4 as well, to $0.880$ and $0.879$, because the mixture in \eqref{eq:synthlabel} makes the mask-wise quantiles nonlinear in the modality indicators, whereas in R1 and R3 the score means \eqref{eq:synthmodel} are linear in them and both methods attain mean coverage between $0.898$ and $0.900$ for every mask. In R4b, where quantile dominance fails, nested pooling under-covers as in \cref{sec:synthetic}, while CP-MDA-Exact keeps its mean coverage at $0.901$ because the richer masks now carry the harder examples, although it still falls below $1-\alpha$ for some mask in $41\%$ of the calibration samples.

\section{Discussion}
\label{sec:discussion}

This section places the results in context, states the main open question, and lists the limitations of the analysis and of the empirical study.

\Cref{thm:validity,thm:oracle,thm:lower} separate two effects of the inclusion order. Validity comes at no cost in the coverage level: under quantile dominance, a mask can be calibrated on scores pooled from masks with fewer modalities, and the procedure remains training-conditionally valid for every mask simultaneously, whatever the missingness mechanism. Sharpness, in contrast, is not improved uniformly. \Cref{thm:lower} shows that over the dominance class the error in per-mask coverage cannot fall below the rate set by the calibration points that carry the exact mask, so any gain from pooling must come from distributions in which a large pooling set has a small discrepancy $\Delta^{-}_A(\bm{s})$. \Cref{thm:oracle} shows that the data-driven choice of pooling set adapts to such distributions without sample splitting. The empirical study is consistent with this picture: nested pooling was valid wherever quantile dominance held, and its sets were smaller than those of inflated mask-wise calibration wherever the latter was trivial (\cref{tab:setsize,tab:baselines}).

\Cref{thm:lower} leaves open whether the adaptivity of \cref{thm:oracle} is itself optimal. A natural formalisation restricts the dominance class to distributions for which a given pooling set has small discrepancy.

\begin{conjecture}[Adaptive minimax rate]
\label{conj:adaptive}
Fix $\alpha\in(0,1)$, mask probabilities $(\pi_{\bm{s}'})_{\bm{s}'\in\Smask}$, a mask $\bm{s}$ with $\pi_{\bm{s}}>0$, a set $A\subseteq\down\bm{s}$ with $\bm{s}\in A$, and $\rho\ge0$. Let $\cP_{\down}(\bm{s};A,\rho)$ be the set of distributions in $\cP^{\mathrm{c}}_{\down}$ with these mask probabilities and $\Delta^{-}_A(\bm{s})\le\rho$. Then, for $n\pi_{\bm{s}}\ge n_0(\alpha)$ with $n_0(\alpha)$ as in \eqref{eq:n0}, and up to constants depending on $\alpha$ and logarithmic factors,
\begin{equation}
\label{eq:conj}
\inf_{\tauhat_{\bm{s}}}\sup_{P\in\cP_{\down}(\bm{s};A,\rho)}\E_P\bigl|F_{\bm{s}}(\tauhat_{\bm{s}})-(1-\alpha)\bigr|\ \asymp\ \min\Bigl\{(n\pi_{\bm{s}})^{-1/2},\ \rho+(n\pi_A)^{-1/2}\Bigr\}.
\end{equation}
\end{conjecture}

The upper bound in \eqref{eq:conj} follows, up to logarithmic factors, from the arguments of \cref{thm:validity,thm:oracle,cor:population} applied to the mask $\bm{s}$ alone with the two candidates $\cA(\bm{s})=\{\{\bm{s}\},A\}$, so that no union bound over other masks is needed, by taking the confidence level of order $n^{-1/2}$ and using $|F_{\bm{s}}(\tauhat_{\bm{s}})-(1-\alpha)|\le1$ to pass from a high-probability bound to the expectation. One route to the lower bound combines the two-point construction in the proof of \cref{thm:lower}, with the perturbation size capped at $\rho$, with a second construction that tilts all masks in $A$ jointly; such a tilt preserves the inclusion order and leaves only the $n_A$ pooled points informative. Establishing \eqref{eq:conj} would show that nested pooling with a candidate family containing $A$ attains the best rate available under the additional knowledge that $A$ is a good pooling set.

\subsection{Limitations}
\label{sec:limitations}

\emph{Cost of the union bound.} The level inflation \eqref{eq:slack} pays $\log(K/\delta)$ with $K=\sum_{\bm{s}}|\cA(\bm{s})|$, which for the depth chain grows as $M2^{M-1}$. A candidate has a finite threshold only if $n_A\ge\log(K/\delta)/(2\alpha^{2})$, which is about $540$ points for $M=10$ and $\alpha=\delta=0.1$, and in the synthetic study with $n=5000$ most thresholds remained infinite at that $M$ (\cref{tab:synthetic}). The bound is also based on Hoeffding's inequality; a sharper tail bound for sums of independent, non-identically distributed indicators, or a smaller candidate family chosen from prior knowledge of the modalities, would reduce this cost.

\emph{Dependence on the score.} Quantile dominance is a property of the conformity score of the fitted model, not of the data alone. On the three benchmarks it held only when the score contained the vacuity term, and it failed on UR-FUNNY for every pair in which text is added (\cref{tab:dominance}). The vacuity term enters the score in the same way for every label, so it orders the quantiles across masks without changing the ranking of labels for a given input, and on AV-MNIST it more than doubled the mean set size of Mondrian calibration (\cref{tab:setsize}). When the condition fails, \cref{thm:validity} still bounds the loss by the local discrepancy \eqref{eq:disclocal}, but this term has to be estimated from the per-mask samples, which are small for rare masks, and in the synthetic regime R4b the $10$th percentile of coverage of nested pooling fell to $0.866$ (\cref{tab:synthetic}).

\emph{Scope of the empirical study.} The real-data experiments use a single trained model per dataset and complete benchmark data from which modalities are removed at inference, with masks assigned uniformly at random to calibration points. They therefore show the behaviour of the procedure under missingness completely at random only; the effect of an informative mechanism was studied in the synthetic regime R4 alone (\cref{tab:baselines_synth}). With about $140$ calibration points per mask, the gains in set size on CMU-MOSEI and UR-FUNNY were modest (\cref{tab:setsize}), and methods with guarantees averaged over calibration draws gave smaller sets (\cref{tab:baselines}); the difference is the price of a guarantee that holds for the realised calibration sample. Finally, the guarantees assume that calibration and test points are drawn from the same distribution of scores given the mask; they are unaffected by a change in mask frequencies, but not by a change in the score distribution under a mask.

\subsection{Conclusion}
\label{sec:conclusion}

Modality-presence masks are ordered by inclusion, and this order can be turned into a calibration principle for multimodal prediction with missing modalities. When removing modalities does not lower the conformity-score quantile at the target level, a mask can be calibrated on scores pooled from masks with fewer modalities. Nested-pooling calibration exploits this with a data-driven choice of pooling set: it is training-conditionally valid for every mask simultaneously under any missingness mechanism, degrades gracefully when the condition fails, and adapts to the best bias--variance trade-off in its candidate family. The minimax lower bound shows that the inclusion order makes validity cheap but cannot make per-mask sharpness uniformly better than mask-wise calibration, so adaptivity is the appropriate target. On synthetic data the bounds held in every setting, and an informative missingness mechanism separated nested pooling from methods that re-mask calibration points. On three multimodal benchmarks the condition held once the score contained a vacuity term, nested pooling with that score kept per-mask coverage valid across calibration samples on all three datasets, unlike every method with an averaged or group-level guarantee, and the failures that occurred without the vacuity term were those that the robustness term of the validity bound predicts. Settling the adaptive minimax rate and designing scores for which the dominance condition holds by construction are the main questions left open.

\vspace{10pt}
\noindent{\sffamily\bfseries Funding}\enspace This research received no specific funding.

\vspace{6pt}
\noindent{\sffamily\bfseries Data Availability}\enspace AV-MNIST, CMU-MOSEI and UR-FUNNY are publicly available through MultiBench \citep{liang2021multibench}.

\vspace{6pt}
\noindent{\sffamily\bfseries Code Availability}\enspace The code used for the experiments is available from the author on reasonable request.

\section*{Declarations}
\noindent{\sffamily\bfseries Conflict of interest}\enspace The author declares no conflict of interest.

\bibliography{references}

@inproceedings{vovk2012conditional,
  author    = {Vovk, Vladimir},
  title     = {Conditional Validity of Inductive Conformal Predictors},
  booktitle = {Proceedings of the Asian Conference on Machine Learning},
  series    = {Proceedings of Machine Learning Research},
  volume    = {25},
  pages     = {475--490},
  year      = {2012},
  note      = {arXiv:1209.2673}
}

@book{vovk2005algorithmic,
  author    = {Vovk, Vladimir and Gammerman, Alex and Shafer, Glenn},
  title     = {Algorithmic Learning in a Random World},
  publisher = {Springer},
  address   = {New York},
  year      = {2005}
}

@inproceedings{ding2023class,
  author    = {Ding, Tiffany and Angelopoulos, Anastasios N. and Bates, Stephen and Jordan, Michael I. and Tibshirani, Ryan J.},
  title     = {Class-Conditional Conformal Prediction with Many Classes},
  booktitle = {Advances in Neural Information Processing Systems},
  volume    = {36},
  pages     = {64555--64576},
  year      = {2023},
  note      = {arXiv:2306.09335}
}

@inproceedings{zaffran2023conformal,
  author    = {Zaffran, Margaux and Dieuleveut, Aymeric and Josse, Julie and Romano, Yaniv},
  title     = {Conformal Prediction with Missing Values},
  booktitle = {Proceedings of the 40th International Conference on Machine Learning},
  series    = {Proceedings of Machine Learning Research},
  volume    = {202},
  pages     = {40578--40604},
  year      = {2023},
  note      = {arXiv:2306.02732}
}

@article{gibbs2025conformal,
  author    = {Gibbs, Isaac and Cherian, John J. and Cand{\`e}s, Emmanuel J.},
  title     = {Conformal Prediction with Conditional Guarantees},
  journal   = {Journal of the Royal Statistical Society Series B: Statistical Methodology},
  volume    = {87},
  number    = {4},
  pages     = {1100--1126},
  year      = {2025},
  doi       = {10.1093/jrsssb/qkaf008},
  note      = {arXiv:2305.12616}
}

@inproceedings{areces2024two,
  author    = {Areces, Felipe and Cheng, Chen and Duchi, John and Kuditipudi, Rohith},
  title     = {Two Fundamental Limits for Uncertainty Quantification in Predictive Inference},
  booktitle = {Proceedings of the Thirty Seventh Conference on Learning Theory},
  series    = {Proceedings of Machine Learning Research},
  volume    = {247},
  pages     = {186--218},
  year      = {2024}
}

@inproceedings{bairaktari2025kandinsky,
  author    = {Bairaktari, Konstantina and Wu, Jiayun and Wu, Zhiwei Steven},
  title     = {Kandinsky Conformal Prediction: Beyond Class- and Covariate-Conditional Coverage},
  booktitle = {Proceedings of the 42nd International Conference on Machine Learning},
  series    = {Proceedings of Machine Learning Research},
  volume    = {267},
  pages     = {2581--2602},
  year      = {2025}
}

@inproceedings{fan2026beyond,
  author    = {Fan, Jiarong and Park, Juhyun and Vo, Thi Phuong Thuy and Brunel, Nicolas J-B.},
  title     = {Beyond Imputation: Mask-Adaptive Conformal Prediction via Tree Embeddings on General Missing Data Mechanisms},
  booktitle = {Advances in Neural Information Processing Systems},
  volume    = {39},
  year      = {2026},
  note      = {arXiv:2611.01724}
}

@misc{moayedikia2026conformal,
  author        = {Moayedikia, Alireza},
  title         = {Conformal Fusion Under Missing Modalities},
  year          = {2026},
  howpublished  = {arXiv preprint arXiv:2608.07183}
}

@article{hoeffding1963probability,
  author    = {Hoeffding, Wassily},
  title     = {Probability Inequalities for Sums of Bounded Random Variables},
  journal   = {Journal of the American Statistical Association},
  volume    = {58},
  number    = {301},
  pages     = {13--30},
  year      = {1963}
}

@inproceedings{liang2021multibench,
  author    = {Liang, Paul Pu and Lyu, Yiwei and Fan, Xiang and Wu, Zetian and Cheng, Yun and Wu, Jason and Chen, Leslie and Wu, Peter and Lee, Michelle A. and Zhu, Yuke and others},
  title     = {{MultiBench}: Multiscale Benchmarks for Multimodal Representation Learning},
  booktitle = {Advances in Neural Information Processing Systems ({NeurIPS}), Datasets and Benchmarks Track},
  year      = {2021}
}

@inproceedings{hasan2019urfunny,
  author    = {Hasan, Md Kamrul and Rahman, Wasifur and Bagher Zadeh, Amir and Zhong, Jianyuan and Tanveer, Md Iftekhar and Morency, Louis-Philippe and Hoque, Mohammed Ehsan},
  title     = {{UR-FUNNY}: A Multimodal Language Dataset for Understanding Humor},
  booktitle = {Proceedings of the Conference on Empirical Methods in Natural Language Processing ({EMNLP})},
  pages     = {2046--2056},
  year      = {2019}
}

@article{bian2023training,
  author    = {Bian, Michael and Barber, Rina Foygel},
  title     = {Training-Conditional Coverage for Distribution-Free Predictive Inference},
  journal   = {Electronic Journal of Statistics},
  volume    = {17},
  number    = {2},
  pages     = {2044--2066},
  year      = {2023},
  doi       = {10.1214/23-EJS2145}
}

@inproceedings{park2020pac,
  author    = {Park, Sangdon and Bastani, Osbert and Matni, Nikolai and Lee, Insup},
  title     = {{PAC} Confidence Sets for Deep Neural Networks via Calibrated Prediction},
  booktitle = {International Conference on Learning Representations},
  year      = {2020},
  note      = {arXiv:2001.00106}
}

@inproceedings{duchi2025few,
  author    = {Duchi, John C.},
  title     = {Sample-Conditional Coverage in Split-Conformal Prediction},
  booktitle = {Advances in Neural Information Processing Systems},
  volume    = {38},
  year      = {2025},
  note      = {arXiv:2503.00220}
}

@inproceedings{jung2023batch,
  author    = {Jung, Christopher and Noarov, Georgy and Ramalingam, Ramya and Roth, Aaron},
  title     = {Batch Multivalid Conformal Prediction},
  booktitle = {International Conference on Learning Representations},
  year      = {2023},
  note      = {arXiv:2209.15145}
}

@misc{zaffran2024predictive,
  author        = {Zaffran, Margaux and Josse, Julie and Romano, Yaniv and Dieuleveut, Aymeric},
  title         = {Predictive Uncertainty Quantification with Missing Covariates},
  year          = {2024},
  howpublished  = {arXiv preprint arXiv:2405.15641}
}

@inproceedings{fan2026mask,
  author    = {Fan, Jiarong and Park, Juhyun and Vo, Thi Phuong Thuy and Brunel, Nicolas J-B.},
  title     = {Mask-Conditional Conformal Prediction: Valid Uncertainty for All Missing Data Mechanisms},
  booktitle = {Proceedings of the 29th International Conference on Artificial Intelligence and Statistics},
  year      = {2026},
  note      = {arXiv:2512.14221}
}

@article{kong2025fair,
  author    = {Kong, Jingsen and Liu, Yiming and Yang, Guangren and Zhong, Ding},
  title     = {Fair Conformal Prediction for Incomplete Covariate Data},
  journal   = {Statistics and Computing},
  volume    = {36},
  pages     = {23},
  year      = {2026},
  doi       = {10.1007/s11222-025-10775-8}
}

@inproceedings{azizi2026conformal,
  author    = {Azizi, Ilia},
  title     = {Conformal Calibration for Multi-Modal Regression with Missing Modalities},
  booktitle = {Proceedings of the Symposium on Conformal and Probabilistic Prediction with Applications},
  series    = {Proceedings of Machine Learning Research},
  volume    = {329},
  pages     = {1--35},
  year      = {2026},
  note      = {arXiv:2608.07795}
}

@inproceedings{gao2026burden,
  author    = {Gao, Ziang and Liu, Pengqi and Yang, Archer Yi and Belbahri, Mouloud and Cresswell, Jesse C. and Asgharian, Masoud},
  title     = {On the Burden of Achieving Fairness in Conformal Prediction},
  booktitle = {Advances in Neural Information Processing Systems},
  volume    = {39},
  year      = {2026},
  note      = {arXiv:2605.14260}
}

@article{dunn2023distribution,
  author    = {Dunn, Robin and Wasserman, Larry and Ramdas, Aaditya},
  title     = {Distribution-Free Prediction Sets for Two-Layer Hierarchical Models},
  journal   = {Journal of the American Statistical Association},
  volume    = {118},
  number    = {544},
  pages     = {2491--2502},
  year      = {2023},
  doi       = {10.1080/01621459.2022.2060112}
}

@misc{mallick2026generalized,
  author        = {Mallick, Soham and Tchetgen Tchetgen, Eric and Dobriban, Edgar and Lee, Yonghoon},
  title         = {Generalized Hierarchical Conformal Prediction},
  year          = {2026},
  howpublished  = {arXiv preprint arXiv:2608.15500}
}

@article{bhattacharyya2024group,
  author    = {Bhattacharyya, Aabesh and Barber, Rina Foygel},
  title     = {Group-Weighted Conformal Prediction},
  journal   = {Electronic Journal of Statistics},
  volume    = {20},
  number    = {1},
  pages     = {1171--1199},
  year      = {2026},
  doi       = {10.1214/26-EJS2506}
}

@inproceedings{han2021trusted,
  author    = {Han, Zongbo and Zhang, Changqing and Fu, Huazhu and Zhou, Joey Tianyi},
  title     = {Trusted Multi-View Classification},
  booktitle = {International Conference on Learning Representations},
  year      = {2021},
  note      = {arXiv:2102.02051}
}

@article{han2023trusted,
  author    = {Han, Zongbo and Zhang, Changqing and Fu, Huazhu and Zhou, Joey Tianyi},
  title     = {Trusted Multi-View Classification with Dynamic Evidential Fusion},
  journal   = {IEEE Transactions on Pattern Analysis and Machine Intelligence},
  volume    = {45},
  number    = {2},
  pages     = {2551--2566},
  year      = {2023},
  doi       = {10.1109/TPAMI.2022.3171983}
}

@inproceedings{karimi2024evidential,
  author    = {Karimi, Hamed and Samavi, Reza},
  title     = {Evidential Uncertainty Sets in Deep Classifiers Using Conformal Prediction},
  booktitle = {Proceedings of the Symposium on Conformal and Probabilistic Prediction with Applications},
  series    = {Proceedings of Machine Learning Research},
  volume    = {230},
  pages     = {1--25},
  year      = {2024}
}

@misc{li2024any2any,
  author        = {Li, Po-han and Yang, Yunhao and Omama, Mohammad and Chinchali, Sandeep and Topcu, Ufuk},
  title         = {{Any2Any}: Incomplete Multimodal Retrieval with Conformal Prediction},
  year          = {2024},
  howpublished  = {arXiv preprint arXiv:2411.10513}
}

@article{barber2023conformal,
  author    = {Barber, Rina Foygel and Cand{\`e}s, Emmanuel J. and Ramdas, Aaditya and Tibshirani, Ryan J.},
  title     = {Conformal Prediction Beyond Exchangeability},
  journal   = {The Annals of Statistics},
  volume    = {51},
  number    = {2},
  pages     = {816--845},
  year      = {2023},
  doi       = {10.1214/23-AOS2276}
}

@article{sadinle2019least,
  author    = {Sadinle, Mauricio and Lei, Jing and Wasserman, Larry},
  title     = {Least Ambiguous Set-Valued Classifiers With Bounded Error Levels},
  journal   = {Journal of the American Statistical Association},
  volume    = {114},
  number    = {525},
  pages     = {223--234},
  year      = {2019},
  doi       = {10.1080/01621459.2017.1395341}
}

@inproceedings{sensoy2018evidential,
  author    = {Sensoy, Murat and Kaplan, Lance and Kandemir, Melih},
  title     = {Evidential Deep Learning to Quantify Classification Uncertainty},
  booktitle = {Advances in Neural Information Processing Systems},
  volume    = {31},
  year      = {2018},
  note      = {arXiv:1806.01768}
}

@inproceedings{ma2022multimodal,
  author    = {Ma, Mengmeng and Ren, Jian and Zhao, Long and Testuggine, Davide and Peng, Xi},
  title     = {Are Multimodal Transformers Robust to Missing Modality?},
  booktitle = {Proceedings of the {IEEE/CVF} Conference on Computer Vision and Pattern Recognition},
  pages     = {18177--18186},
  year      = {2022}
}

@article{liang2023algorithmic,
  author    = {Liang, Ruiting and Barber, Rina Foygel},
  title     = {Algorithmic Stability Implies Training-Conditional Coverage for Distribution-Free Prediction Methods},
  journal   = {The Annals of Statistics},
  volume    = {53},
  number    = {4},
  pages     = {1457--1482},
  year      = {2025},
  doi       = {10.1214/25-AOS2510}
}

\end{document}